\pdfoutput=1
\documentclass[10pt,twocolumn,letterpaper]{article}

\usepackage[pagenumbers]{cvpr}
\usepackage[utf8]{inputenc}
\usepackage[T1]{fontenc}
\usepackage[table]{xcolor}
\usepackage{tabularx}
\usepackage{multirow}
\usepackage{tikz}
\usepackage{stfloats}
\usepackage[accsupp]{axessibility}

\newcommand\blfootnote[1]{%
  \begingroup
  \renewcommand\thefootnote{}\footnote{#1}%
  \addtocounter{footnote}{-1}%
  \endgroup
}
\newcommand{\parag}[1]{\par\noindent\textbf{#1}\enspace}
\newcommand{\methodname}{EVATalk\xspace}
\newcommand{\venue}[1]{\,{\scriptsize\color{gray}#1}}
\newcommand{\grp}[2]{\multirow{#1}{*}{\rotatebox[origin=c]{90}{\footnotesize #2}}}
\definecolor{ours}{gray}{0.92}
\definecolor{lightcyan}{rgb}{0.88,0.95,1}
\AtBeginDocument{\crefname{appendix}{Sec.}{Secs.}\Crefname{appendix}{Section}{Sections}}

\DeclareRobustCommand{\solidellipse}{%
  \tikz[baseline=-0.5ex]\draw (0,0) ellipse (0.8em and 0.4em);%
}
\DeclareRobustCommand{\dashedellipse}{%
  \tikz[baseline=-0.5ex]\draw[dashed] (0,0) ellipse (0.8em and 0.4em);%
}

\definecolor{cvprblue}{rgb}{0.21,0.49,0.74}
\usepackage[breaklinks,colorlinks,allcolors=cvprblue]{hyperref}
\def\confName{CVPR}
\def\confYear{2027}

\title{\methodname: Accurate and Diverse Speech-driven 3D Facial Animation Synthesis\\with Empirical Variational Autoencoders}

\author{
Ananta R. Bhattarai$^{1}$ \qquad
Helge Rhodin$^{1}$ \qquad
Vladislav Golyanik$^{1, 2}$ \qquad
Kaede Shiohara$^{1, 3}$ \\[0.5em]
$^{1}$Bielefeld University \qquad
$^{2}$MPI for Informatics, SIC \qquad
$^{3}$The University of Tokyo
}

\begin{document}
\twocolumn[{%
\renewcommand\twocolumn[1][]{#1}%
\maketitle
\vspace{-15pt}
\begin{center}
\begin{minipage}[t]{0.53\textwidth}
  \centering
 \includegraphics[width=\linewidth,height=5.3cm,keepaspectratio]{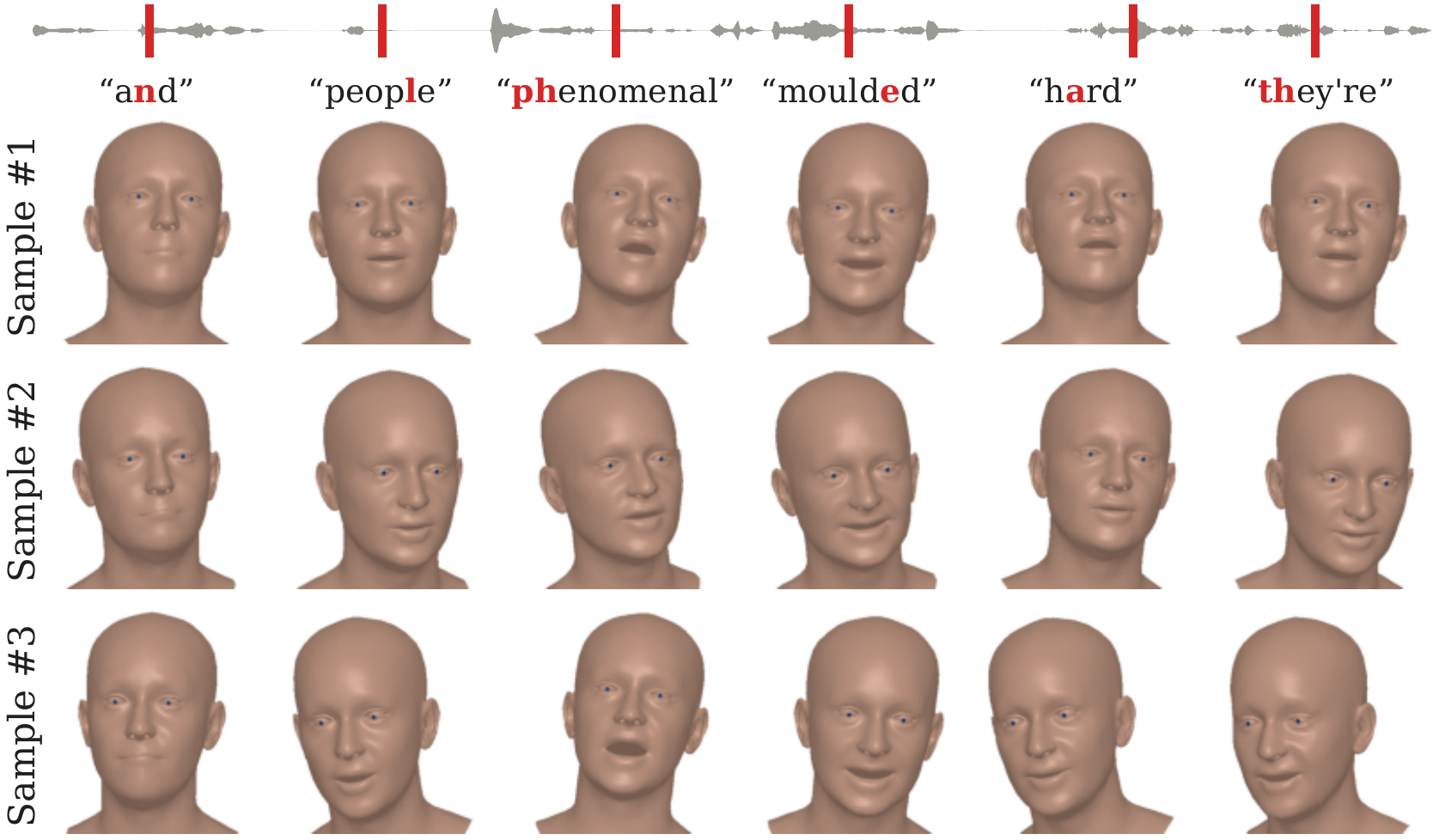}\\[2pt]
\end{minipage}\hfill
\begin{minipage}[t]{0.45\textwidth}
  \centering
  \includegraphics[width=\linewidth,height=5.3cm,keepaspectratio]{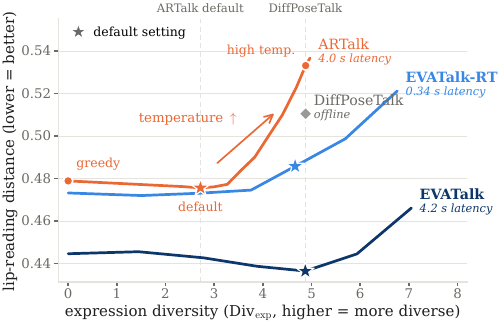}\\[2pt]
\end{minipage}
\vspace{-4pt}
\captionof{figure}{\textbf{Diverse samples and lip accuracy of EVATalk.}
\textbf{Left.} Three EVATalk samples from the same audio clip, shown at the red markers.
Lips follow the audio while head poses differ.
\textbf{Right.} Lip-reading distance vs.\ expression diversity on TFHP.
Curves sweep the sampling temperature of ARTalk and, for ours, a single
factor that scales the per-group temperatures of \emph{latent-informed}
sampling; DiffPoseTalk is shown at its default setting only.
Lip-reading distance (lower is better) is the feature distance of a pretrained lip-reading network~\cite{ma2021dctcn, ma2022training} between generated and ground-truth renders, which EMOTE~\cite{EMOTE:2023} uses as a training loss.
EVATalk is the most lip-accurate at every diversity, and EVATalk-RT matches ARTalk's lip-reading distance at 12$\times$ lower latency.}
\label{fig:teaser}
\end{center}
\vspace{5pt}
}]
\begin{abstract}
Speech-driven 3D facial animation is a one-to-many problem.
Speech largely determines the lip motion, whereas upper-face expressions and head pose vary freely.
Deterministic methods cannot model this one-to-many mapping.
Generative methods can, but they trade lip accuracy against sample diversity, and latency against animation quality.
 We propose EVATalk, which builds on the Empirical Variational Autoencoder (EVA) and samples continuous motion latents autoregressively from a learned, audio-conditioned prior.
We find that a subset of our latents is largely specific to head, upper-face, or lip motion.
Sampling these groups at their own temperatures, which we call latent-informed sampling, increases diversity without compromising lip accuracy.
Experiments show that EVATalk reduces lip vertex error by 20\% over DiffPoseTalk at similar diversity, and by 4\% over ARTalk while generating 1.8$\times$ the expression diversity and 2.7$\times$ the head-pose diversity.
Our streaming variant, EVATalk-RT, reduces latency 12$\times$ relative to ARTalk at the cost of 5\% higher lip vertex error.
\end{abstract}

\vspace{-5mm}
\section{Introduction}
\blfootnote{Code: \href{https://github.com/anantarb/EVATalk}{https://github.com/anantarb/EVATalk}}
 Speech-driven 3D facial animation generates realistic 3D face mesh sequences from audio for computer games, animated movies, and virtual avatars.
The mapping from speech to facial motion, however, is one-to-many.
The audio largely determines the lip motion, whereas upper-face expressions, blinks, and head pose vary freely across deliveries of the same utterance.
A method thus must synchronize the lips accurately, generate diverse expressions and head motion from the same audio, and run with low latency.

Deterministic methods~\cite{Karras2017AudiodrivenFA, VOCA2019, Fan2021FaceFormerS3, xing2023codetalker, peng2023selftalk, nocentini2024scantalk3dtalkingheads, Xiangyu2024unitalker} produce a single motion sequence per audio clip and thus cannot model this one-to-many mapping.
Generative methods~\cite{FaceDiffuser2023, diffspeaker2025, sun2024diffposetalk, yang2026streamingtalker, Chu2025ARTalkS3} produce diverse motion, but their lip accuracy is low overall or drops as diversity increases (\cref{fig:teaser}), a trade-off also noted by Dan\v{e}\v{c}ek \etal~\cite{danecek2025thunder}.
The generative methods we compare with~\cite{sun2024diffposetalk, yang2026streamingtalker, Chu2025ARTalkS3}  also do not support low-latency generation for interactive use, mainly because they need the whole clip or seconds of future audio (\cref{tab:online}).
We see two main reasons for this: (1) sampling that creates diversity also perturbs lip movements, which should instead follow the audio, and (2)  motion is generated in windows of several seconds, or from an encoding of the whole clip, which both provide future audio for accurate lip synchronization but cause high latency.

To address these limitations, we propose EVATalk, which represents motion as a sequence of \emph{continuous} latents sampled from a \emph{learned, audio-conditioned autoregressive prior}.
It builds on the Empirical Variational Autoencoder (EVA)~\cite{shiohara2026empirical}, which replaces the fixed Gaussian prior of a variational autoencoder (VAE)~\cite{kingma2014auto} with a learned autoregressive one and samples with high fidelity without iterative denoising.
Earlier sequential VAEs also learn priors conditioned on the past~\cite{chung2015vrnn, krishnan2017dmm, denton2018svg}, and EVA adds a single causal transformer that both decodes and predicts the prior.
As we will show, the learned prior over continuous latents addresses the trade-off between lip accuracy and diversity, while autoregressive generation with a bounded audio lookahead balances latency against quality.
Our analysis further shows that a small subset of EVATalk's latents is largely specific to head, upper-face, or lip motion (\cref{fig:factor_map}).
Such semantic separation had not been demonstrated by existing methods with a standard prior or discrete tokens.
This structure enables us to introduce \emph{latent-informed sampling}, which sets the sampling temperature per latent group and increases diversity without sacrificing  lip accuracy (\cref{tab:latent_sampling}).

EVATalk adapts EVA to speech-driven 3D facial animation by (i) conditioning on audio via sliding-window cross-attention with a fixed lookahead, which bounds the future audio needed and allows a streaming variant, (ii)  making the encoder block-causal, so that a short motion prefix captures speaker-specific style, and (iii) generating arbitrarily long sequences in overlapping windows (\cref{sec:method}).

\begin{table}[t]
\centering
\caption{\textbf{Audio and motion latency.} Audio latency is the future audio needed before the first frame, motion latency the time to compute it on one NVIDIA RTX 5000 Ada GPU.
Prior methods encode the entire audio clip~\cite{sun2024diffposetalk,yang2026streamingtalker} or need 4\,s of future audio~\cite{Chu2025ARTalkS3}, which limits interactive applications.}
\label{tab:online}
\renewcommand{\arraystretch}{1.15}
\resizebox{\linewidth}{!}{%
\begin{tabular}{l | cc |c}
\hline
Methods & Audio Latency & Motion Latency & Total Latency\\
\hline\hline
DiffPoseTalk\venue{SIGGRAPH'24} & Offline & 1.10\,s & Offline \\
ARTalk\venue{SIGGRAPH Asia'25} & 4.0\,s & 35.5 \,ms & 4.04\,s \\
StreamingTalker\venue{AAAI'26 Oral} &  Offline & 29.9\,ms & Offline\\
\rowcolor{lightcyan}
EVATalk-RT & 0.32\,s & 16.2\,ms & 0.34\,s\\
\hline
\end{tabular}}
\end{table}

Experiments on standard benchmarks~\cite{sun2024diffposetalk, VOCA2019} show that \methodname reduces lip vertex error on the Talking Face with Head Poses (TFHP) dataset by 20\% over the diffusion-based DiffPoseTalk~\cite{sun2024diffposetalk} at similar diversity, and by 4\% over the autoregressive ARTalk~\cite{Chu2025ARTalkS3} while generating 1.8$\times$ the expression diversity and 2.7$\times$ the head-pose diversity.
 Our streaming variant, EVATalk-RT, reduces latency 12$\times$ relative to ARTalk while remaining more diverse, at the cost of 5\% higher lip vertex error.

To summarize, our contributions are:
\begin{itemize}
  \item we propose EVATalk, which adapts EVA~\cite{shiohara2026empirical} to speech-driven 3D facial animation;
  \item we show that some latents are largely specific to one facial region, and build \emph{latent-informed sampling} on them; and
  \item we propose EVATalk-RT, a variant with a streaming audio encoder and a short lookahead for low latency.
\end{itemize}

\section{Related work}

\parag{Deterministic speech-driven 3D facial animation.}
Early approaches~\cite{Karras2017AudiodrivenFA, Pham2018, yang2018visemenet, VOCA2019, richard2020audiogazedrivenfacialanimation, Fan2022joint, wang20213dtalkemolearningsynthesize3d} formulate the task as deterministic regression from audio to the parameters of a 3D Morphable Model (3DMM)~\cite{blanz1999morphable} or a face rig, or to the vertex coordinates of the face.
Karras \etal~\cite{Karras2017AudiodrivenFA} and VOCA~\cite{VOCA2019} pioneered this direction with convolutional networks that predict vertex positions or per-vertex offsets of a template mesh from audio features.
FaceFormer~\cite{Fan2021FaceFormerS3} introduced a transformer  encoder-decoder that encodes long-term audio context and predicts the mesh sequence autoregressively.
CodeTalker~\cite{xing2023codetalker} improved lip synchronization and expressiveness by casting the prediction as a code query over a discrete motion codebook.
Other works refined the speech-to-motion mapping through self-supervised lip-reading consistency~\cite{peng2023selftalk}, hierarchical speech features~\cite{Chu2023CorrTalkCB}, supervision from 2D talking-face models~\cite{zhuang2025learn2talk}, pseudo multi-modal features~\cite{han2024pmmtalk}, and hybrid transformer-Mamba architectures~\cite{jafari2026jambatalk}.
Subsequent works addressed personalization~\cite{Thambiraja2023Imitator, chai2024personalized} and emotion control~\cite{peng2023emotalk, EMOTE:2023}.
ScanTalk~\cite{nocentini2024scantalk3dtalkingheads} animates meshes of arbitrary topology, and UniTalker~\cite{Xiangyu2024unitalker} unifies datasets with heterogeneous annotations in a single model.
These models, however, produce a single motion sequence per audio clip and cannot capture the one-to-many mapping.
Trained with regression losses, they average over plausible motions, which over-smooths lip articulation and collapses weakly speech-correlated motion, such as upper-face expressions and head motion, toward its mean.

\parag{Generative speech-driven 3D facial animation.}
To capture the one-to-many mapping between speech and facial motion, recent methods adopt generative formulations, from sampling an autoregressive prior over a categorical latent space~\cite{Richard2021MeshTalk3F, Chu2025ARTalkS3} to, most commonly, diffusion~\cite{thambiraja2025diface, FaceDiffuser2023, chen2025diffusiontalker, diffspeaker2025, aneja2023facetalk, Lin2025GLDiTalker, Zhao2024Media2Face, sun2024diffposetalk}.
FaceDiffuser~\cite{FaceDiffuser2023} first applied diffusion to this task, DiffSpeaker~\cite{diffspeaker2025} introduces a transformer denoiser with biased conditional attention, and DiffPoseTalk~\cite{sun2024diffposetalk} jointly generates expressions and head pose conditioned on a reference style.
These methods, however, denoise the entire sequence, or long windows of it, jointly from an encoding of the complete audio.
The latency before the first frame thus grows with the length of the utterance.
StreamingTalker~\cite{yang2026streamingtalker} streams the output by generating frames autoregressively with a lightweight diffusion head, but still encodes the full utterance with a non-causal audio encoder.
Closest to our work, ARTalk~\cite{Chu2025ARTalkS3} combines a multi-scale discrete motion codebook with an autoregressive model for faster inference, but trades diversity against  lip accuracy (\cref{fig:teaser}).
In contrast, EVATalk operates on a \emph{continuous} latent space.
It builds on EVA~\cite{shiohara2026empirical}, a VAE with a learned autoregressive prior over continuous latents.
Learned priors conditioned on the past have a long history in sequential VAEs~\cite{chung2015vrnn, krishnan2015dkf, krishnan2017dmm, denton2018svg, hafner2019planet, chen2022transdreamer} and human motion prediction~\cite{bie2022hitdvae}.
To the best of our knowledge, no such model with continuous latents has been used for speech-driven facial animation.
Part of our latent space is also interpretable, and \emph{latent-informed sampling} uses it to diversify expressions and head motion without sacrificing lip accuracy.
A streaming variant, EVATalk-RT, reduces the latency for interactive applications such as conversational avatars.

\section{Preliminaries and notation}
\label{sec:preliminaries}

 We build on the Empirical Variational Autoencoder (EVA)~\cite{shiohara2026empirical}, a generative model for continuous-valued sequences.
 It improves over prior continuous-valued autoregressive models~\cite{Graves2013GeneratingSW, tschannen2024givt} by learning an autoregressive latent prior from the training data, which enables high-fidelity ancestral sampling.
Sequential VAEs learn a latent prior conditioned on the past jointly with the posterior through a per-step KL divergence~\cite{chung2015vrnn, krishnan2017dmm, denton2018svg, hafner2019planet}.
Some use a bidirectional posterior~\cite{krishnan2015dkf, krishnan2017dmm, bie2022hitdvae} or a causal transformer~\cite{chen2022transdreamer}.
EVA combines these parts in one model, in which a single causal transformer both decodes each step from the latents alone and predicts the prior.
Given a sequence $x_{1:T}$ with condition $c$ and latents $z_{1:T}$, EVA assumes a causal decoder, an autoregressive prior, and a mean-field posterior:
\begin{equation}
\begin{aligned}
p(x \mid z, c) &= \prod_{t=1}^{T} p_\theta(x_t \mid z_{1:t}, c), \\
p(z \mid c) &= \prod_{t=1}^{T} p_\omega(z_t \mid z_{1:t-1}, c), \\
q(z \mid x, c) &= \prod_{t=1}^{T} q_\phi(z_t \mid x, c),
\end{aligned}
\end{equation}
where $p_\omega(z_1 \mid z_{1:0}, c) := p_\omega(z_1 \mid c)$.
The encoder $q_\phi$ and the prior predictor $p_\omega$ both output diagonal Gaussians, with $p_\omega(z_t \mid z_{1:t-1}, c) = \mathcal{N}(z_t; \hat{\mu}_t, \hat{\sigma}_t^2)$ where $\hat{\mu}_t = \mu_\omega(z_{1:t-1}, c)$ and $\hat{\sigma}_t = \sigma_\omega(z_{1:t-1}, c)$.
For brevity, we write $q_t := q_\phi(z_t \mid x, c)$ and $p_t := p_\omega(z_t \mid z_{1:t-1}, c)$.
Substituting these factorizations into the conditional evidence lower bound gives a per-step objective:
\begin{equation}
\begin{aligned}
\mathcal{L}_{\text{EVA}} = \sum_{t=1}^{T} \Big(
    &\mathbb{E}_{q_\phi(z_{1:t-1} \mid x, c)} \big[ D_{\text{KL}}(q_t \,\|\, p_t) \big] \\
    &- \mathbb{E}_{q_\phi(z_{1:t} \mid x, c)} \big[ \log p_\theta(x_t \mid z_{1:t}, c) \big] \Big).
\end{aligned}
\end{equation}

In practice, the encoder is a full-attention transformer, and the decoder and the predictor share a causal transformer backbone, so the learned prior adds only two linear heads.
At inference, latents are sampled ancestrally, $z_1 \sim p_\omega(z_1 \mid c)$ and $z_t \sim p_\omega(z_t \mid z_{1:t-1}, c)$, and each output step is decoded causally from $p_\theta(x_t \mid z_{1:t}, c)$.
 We use EVA to model facial motion as a continuous-valued sequence without vector quantization, and adapt its architecture to speech in \cref{sec:method}.

\parag{3D face representation.} Following previous work~\cite{sun2024diffposetalk, Chu2025ARTalkS3}, we represent the face with the FLAME~\cite{FLAME:SiggraphAsia2017} 3D morphable model.
A motion sequence is $m \in \mathbb{R}^{K \times 54}$, where $K$ is the number of frames and each frame concatenates the first 50 expression coefficients, the 3 global head rotation components (axis-angle), and the jaw pitch angle.
 We set the remaining pose parameters and the shape to zero, and FLAME gives the mesh vertices $V$ of each frame.

\begin{figure*}[t!]
    \centering
    \includegraphics[width=\textwidth]{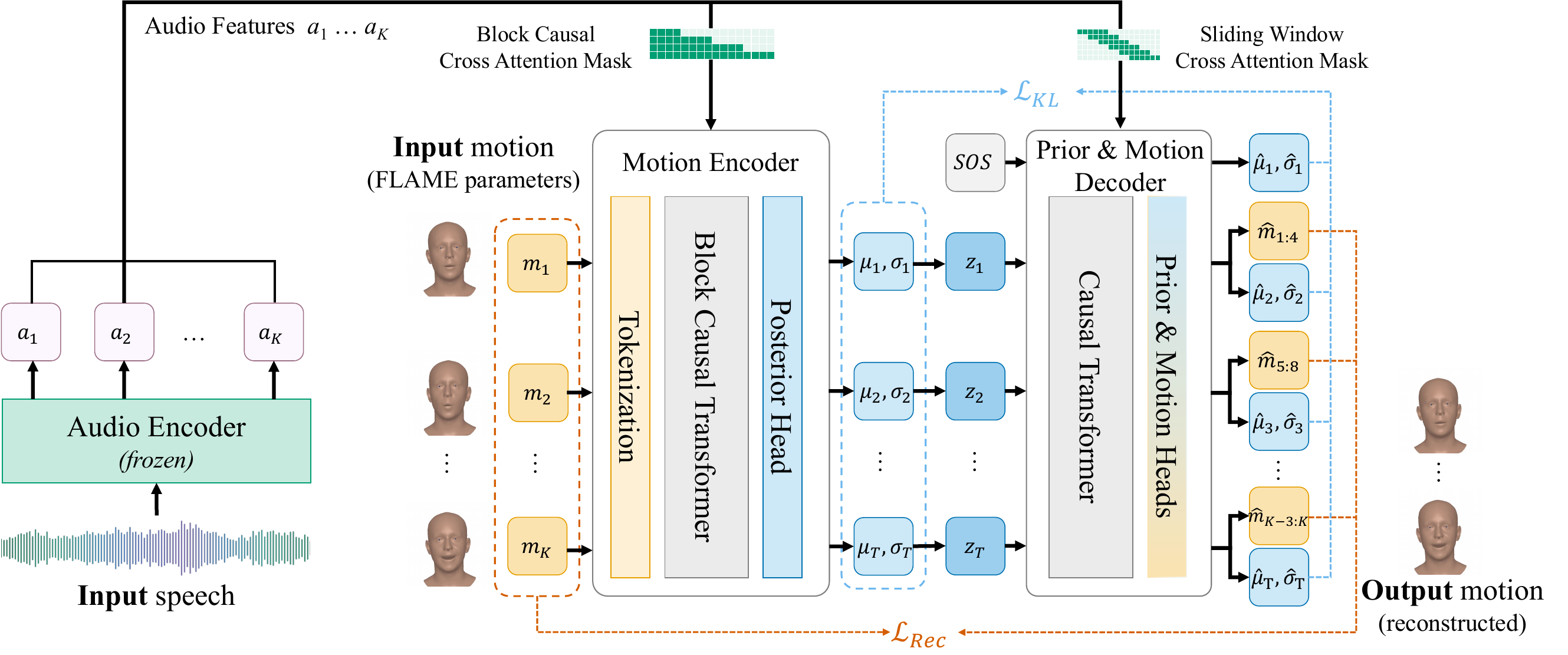}
    \caption{\textbf{Overview of EVATalk training.} A frozen audio encoder maps the speech to one feature per motion frame (\cref{sec:method-audio-enc}).
    The block-causal motion encoder maps the tokenized FLAME motion $m$ and the audio to the posterior $\mu_t, \sigma_t$ of the latents $z_t$ (\cref{sec:method-encoder}).
    A causal transformer, attending to the audio through a sliding window, predicts the prior $\hat{\mu}_t, \hat{\sigma}_t$ of each latent from the previous ones and reconstructs the motion $\hat{m}$ (\cref{sec:method-decoder}).
    We train the model with the losses of \cref{sec:method-loss}.
    \Cref{fig:inference} shows inference.
    }
    \label{fig:training}
\end{figure*}

\section{Method}
\label{sec:method}

Given a speech signal, our goal is to generate a FLAME motion sequence $\hat{m} \in \mathbb{R}^{K \times 54}$.
EVA (\cref{sec:preliminaries}) was demonstrated on fixed-length, class-conditional generation.
Our setting differs in three ways: the audio condition is a dense signal that must stay frame-aligned with the output, the motion should reflect the speaker's style, and utterances can be far longer than a training clip.
We address them with sliding-window audio cross-attention (\cref{sec:method-decoder}), a block-causal encoder (\cref{sec:method-encoder}), and overlapping-window inference (\cref{sec:method-inference}), as \cref{fig:training,fig:inference} show.

\subsection{Audio encoder}
\label{sec:method-audio-enc}
We extract speech features with the self-supervised XLS-R model~\cite{babu22_interspeech}, a multilingual wav2vec~2.0~\cite{baevski2020wav2vec} with 300M parameters, which we keep frozen during training.
Given raw audio sampled at 16\,kHz, it outputs 1024-dimensional features at 50\,Hz.
To match the 25\,fps of the motion, we keep every other feature, so that a motion sequence of $K$ frames is paired with $K$ audio features $a \in \mathbb{R}^{K \times 1024}$.
For \methodname-RT, we use the frozen encoder of the causal Mimi codec~\cite{defossez2024moshi}, whose features depend only on past audio and can thus be computed while streaming.
We duplicate each of its 12.5\,Hz, 512-dimensional features to match the motion frame rate, giving $a \in \mathbb{R}^{K \times 512}$.

\subsection{Motion encoder}
\label{sec:method-encoder}
The motion encoder $q_\phi$ maps a motion sequence $m \in \mathbb{R}^{K \times 54}$ conditioned on its audio features $a$ to latents $z \in \mathbb{R}^{T \times D}$, where $T = K/4 = 100$ is the number of motion tokens and $D = 64$ is the latent dimension.

\parag{Tokenization.} We normalize each motion channel with dataset statistics and group every 4 consecutive frames into one token of dimension $4 \times 54 = 216$, which we project linearly to the transformer width of 512.
Each latent step thus covers 0.16\,s of motion.
In terms of EVA (\cref{sec:preliminaries}), the sequence $x_{1:T}$ is the motion token sequence and the condition $c$ is the audio feature sequence $a$.

\parag{Block-causal transformer.}  To encode a short motion prefix on its own at inference, we make our encoder block-causal, unlike the full-attention encoder of EVA.
We partition the tokens into blocks of 25 tokens (100 frames, 4\,s), and a token in block $b$ attends only to tokens in blocks $1, \dots, b$.
We inject the audio through cross-attention under the same block-causal mask, so each token sees only the audio of its own and preceding blocks.
To align the two modalities, we use rotary positional embeddings~\cite{su2021roformer} in which each audio frame takes the position of the motion token it belongs to.
 The encoder has 8 layers of self-attention, audio cross-attention, and a feed-forward network, with 8 attention heads.
Because of the block causality, the latents of the first block depend only on its 100 frames of motion and audio.
The same encoder thus extracts the speaker's style without a separate style encoder.

\parag{Posterior.} Two linear heads map the transformer output to the mean $\mu_t$ and log-variance $\log \sigma_t^2$ of the diagonal Gaussian posterior $q_\phi(z_t \mid m, a)$, from which we sample with the reparameterization trick~\cite{kingma2014auto}.

\subsection{Motion prior and decoder}
\label{sec:method-decoder}
\begin{figure}[t!]
    \centering
    \includegraphics[width=\columnwidth]{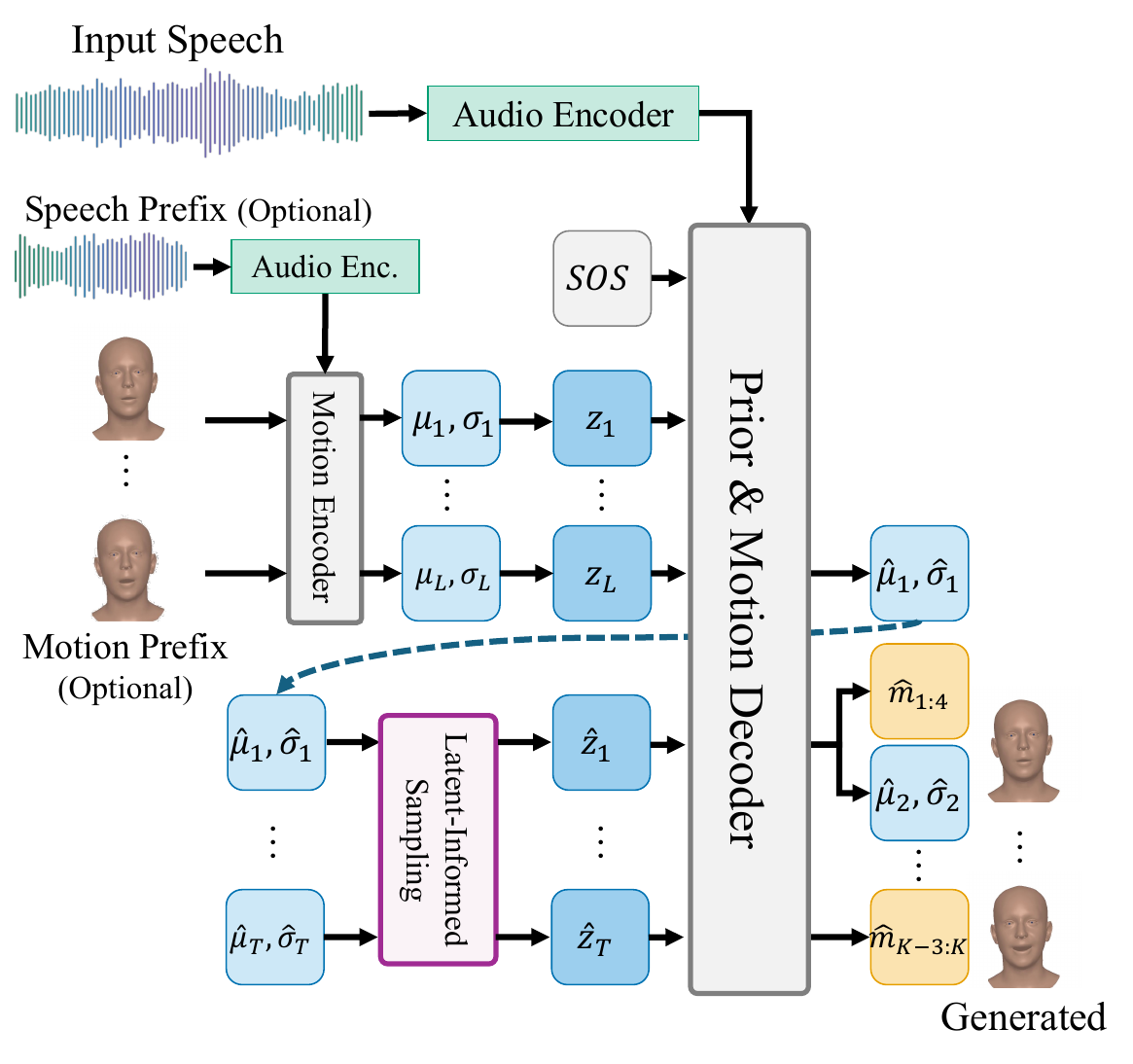}
    \caption{\textbf{EVATalk inference within one generation window.} The optional motion prefix is encoded into the first $L$ latents.
The remaining latents are sampled autoregressively from the prior, with per-group temperatures, and decoded to motion (\cref{sec:method-inference}).
    }
    \label{fig:inference}
\end{figure}

Following EVA, the prior $p_\omega$ and the decoder $p_\theta$ share a single causal transformer.
Its input is the sequence $(\texttt{SOS}, z_1, \dots, z_T)$, where \texttt{SOS} is a learned start-of-sequence embedding.
We project each latent linearly to the transformer width.
The hidden state at position $t$ feeds both a prior head, which predicts the distribution of $z_{t+1}$, and a decoder head, which reconstructs the motion of $z_t$.
During training, the inputs are posterior samples $z_t \sim q_\phi(z_t \mid m, a)$.
At inference, we sample them from the prior and feed them back autoregressively (\cref{fig:inference,sec:method-inference}).

\parag{Causal transformer.} To bound the future audio that each latent needs, we let each position attend to itself, all earlier positions, and the audio within a sliding window.
Position $t$ sees audio frames $[4(t-1),\, 4t + 100)$, \ie, the frames of its own token and the following 100 frames. Each token thus needs at most 4.16\,s of future audio, its own 4~frames plus the 100-frame lookahead.
The transformer accesses past audio only through the previous latents.
As the window is defined relative to each position and does not depend on the sequence length, each position attends to the same audio frames in training and in our overlapping-window inference, for sequences of any length.
This lookahead matches that of ARTalk~\cite{Chu2025ARTalkS3}, which generates motion in 4-second windows.
For the streaming \methodname-RT variant, we shorten the lookahead to 4 frames, so that $t$ sees only $[4(t-1),\, 4t + 4)$.
Together with the causal Mimi features, each token then needs at most 0.32\,s of future audio, its own 4 frames plus the lookahead.
This reduces the latency from 4.19 to 0.34\,s.
As in the encoder, audio frames share the rotary position of their motion token.
The network has 8 layers, 8 heads, and a width of 512.

\parag{Prior.} Two linear heads map the hidden state at positions $0, \dots, T-1$ to the mean $\hat{\mu}_t$ and log-variance $\log\hat{\sigma}_t^2$ of the prior $p_\omega(z_t \mid z_{1:t-1}, a) = \mathcal{N}(z_t; \hat{\mu}_t, \hat{\sigma}_t^2)$ for $t = 1, \dots, T$.

\parag{Decoder.} A linear head maps the hidden state at positions $1, \dots, T$ to motion tokens, which  we reshape into 4 frames each and denormalize to give $\hat{m}_{1:K}$.

\subsection{Training}
\label{sec:method-loss}
We train the encoder, prior, and decoder jointly with
\begin{equation}
    \mathcal{L} = \lambda_{\text{KL}}\mathcal{L}_{\text{KL}} + \mathcal{L}_{\text{rec}} + \mathcal{L}_{\text{geom}},
\end{equation}
 where the first two terms implement the EVA objective (\cref{sec:preliminaries}), $\mathcal{L}_{\text{KL}}$ is the closed-form KL divergence between the posterior and the learned prior, $\mathcal{L}_{\text{rec}}$ is an L1 loss on the motion parameters that replaces the Gaussian log-likelihood and puts extra weight on the pose, and the hyperparameter $\lambda_{\text{KL}}$ controls the influence of the KL term.

We add a geometric term $\mathcal{L}_{\text{geom}} = \mathcal{L}_{\text{head}} + \mathcal{L}_{\text{mesh}} + \mathcal{L}_{\text{upper}}$, which supervises the head rotation, the decoded FLAME vertices with emphasis on the lips, and clip-level statistics of the upper-face motion, which per-frame losses tend to average out.
\Cref{sec:supp_losses} gives the definitions and the weights, which are fixed for all experiments.
During training, we zero out the audio features for 20\% of the clips, which lets us measure how much the motion depends on audio (\cref{tab:latent_audio}).

\begin{figure}[t]
\centering
\includegraphics[width=\columnwidth]{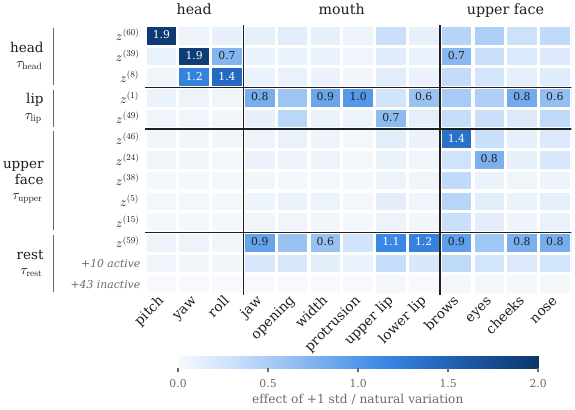}
\caption{\textbf{Latent factor map of EVATalk.} Each row is a latent, each column a facial motion.
A cell shows how strongly shifting that latent by one standard deviation moves that motion, where 1 equals the motion's natural variation in real data (values $\geq 0.6$ are printed).
Rows are grouped by the region they mainly move.
The last rows count the remaining 10 active and 43 inactive latents. Computed on 119 test clips, which are used for illustration only.}
\label{fig:factor_map}
\end{figure}

\subsection{Inference}
\label{sec:method-inference}

\Cref{fig:inference} shows inference within one generation window.

\parag{Motion prefix (optional).} The block-causal encoder lets us encode a motion prefix that spans whole blocks.
Given a motion prefix of $4L$ frames and its audio, where $L$ is a multiple of the block size of 25 tokens, we take the posterior means of the encoder as the first latents $z_{1:L}$.
These latents carry the speaker's style, and generation continues from them.
Without a prefix ($L = 0$), generation starts from the start token alone.
Most of the benefit comes from the first 100 frames, so we use $L = 25$ tokens (100 frames) by default (\cref{sec:supp_prefix}, \cref{tab:prefix_length}).

\parag{Latent-informed sampling.} At each autoregressive step, we sample $\hat{z}_t = \hat{\mu}_t + \tau \odot \exp\!\big(\tfrac{1}{2}\log\hat{\sigma}_t^2\big) \odot \epsilon$ with $\epsilon \sim \mathcal{N}(0, I)$, feed $\hat{z}_t$ back, and read its 4 frames of motion from the decoder head at the same position.
With a scalar $\tau$, all latent dimensions share one temperature, which we call uniform sampling.
However, individual latents of EVATalk drive specific facial motions (\cref{fig:factor_map}).
For instance, $z^{(60)}$, $z^{(39)}$, and $z^{(8)}$ drive head pitch, yaw, and roll, and $z^{(46)}$ and $z^{(24)}$ drive the brows and eyes.
A few latents, such as $z^{(59)}$, affect both the lips and the upper face.
This structure emerges without direct supervision and recurs in independently trained models, including EVATalk-RT (\cref{supp:latent_analysis}, \cref{fig:factor_map_rt}).
We thus propose \emph{latent-informed sampling}, which groups the latents by the facial region they control and samples each group at its own temperature (\cref{sec:latent-informed}).
\Cref{supp:latent_analysis} defines the active latents and the grouping rule.

\parag{Overlapping-window inference.} To generate sequences longer than the training clips, we process windows of $W$ tokens, where $W = 100$ tokens (400 frames) matches the training length.
Each window sees only its own $4W$ frames of audio, with the audio past its end set to zero.
Since the wav2vec~2.0 encoder is itself a transformer, we compute the features of each position only from the window's audio up to the end of its cross-attention window (in training, over the whole clip).
No feature thus depends on audio beyond the decoder's lookahead, which bounds the latency.
\methodname-RT needs no such recomputation since Mimi is causal and runs once on the audio stream.
 The first window starts from $(\texttt{SOS}, z_{1:L})$ and generates the remaining $W - L$ tokens.
 Each subsequent window advances by a stride of $S \le W$ tokens.
It starts from \texttt{SOS} followed by the last $W - S$ latents of the previous window and generates $S$ new tokens.
Consecutive windows stay consistent through the $W - S$ latents they share.
We use $S=50$, which balances accuracy and speed (\cref{supp:overlapping_inference}, \cref{tab:stride}).
For EVATalk, the window boundaries are no more visible than the chunk boundaries of prior methods (\cref{supp:seam_analysis}, \cref{tab:seams}).

\begin{table*}[t]
\centering
\caption{\textbf{Quantitative comparison on the TFHP dataset.} LVE, Lip Vel., and MOD are in mm, FDD in $10^{-5}$\,m, Div.\ Exp.\ in $10^{-4}$\,m, and Div.\ HP in rad.
For stochastic methods, we generate 10 samples per clip and report the mean and standard deviation over the 10 resulting test-set runs.
Lip Read.\ is computed on renders of the first sample.
 ScanTalk and UniTalker are evaluated zero-shot, with each frame rigidly aligned to the ground truth.
Both EVATalk variants use \emph{latent-informed sampling} at a diversity close to DiffPoseTalk's.
FPS is the throughput given the full audio, including audio encoding.
Latency is the required future audio plus the compute time to the first frame, and ``Offline'' means that the complete audio is encoded first.
Best results are in \textbf{bold}.
``$^\ddagger$'': retrained on TFHP with the official schedule.
    }
\label{tab:quant}
\vspace{-5pt}
\renewcommand{\arraystretch}{1.15}
\resizebox{\textwidth}{!}{%
\begin{tabular}{l | ccccc | cc | cc}
\hline
Methods & LVE$\downarrow$ & Lip Vel.$\downarrow$ & Lip Read.$\downarrow$ & MOD$\downarrow$ & FDD$\downarrow$ & Div. Exp.$\uparrow$ & Div. HP$\uparrow$ & Latency$\downarrow$ & FPS$\uparrow$  \\
\hline\hline
ScanTalk\venue{ECCV'24} & 12.95 & 1.887 & 0.673 & 4.38 & 19.33 & N/A & N/A & Offline & 391 \\
UniTalker\venue{ECCV'24} & 12.73 & 1.685 & 0.563 & 4.63 & 17.56 & N/A & N/A & Offline & \textbf{6604} \\
DiffPoseTalk\venue{SIGGRAPH'24} & 10.54$\pm$0.04 & 1.750$\pm$0.003 & 0.511 & 3.53$\pm$0.01 & 12.76$\pm$0.21 & \textbf{4.88} & 0.090 & Offline & 91 \\
StreamingTalker$^\ddagger$\venue{AAAI'26 Oral} & 12.14$\pm$0.17 & 1.615$\pm$0.017 & 0.631 & 3.75$\pm$0.05 & 24.61$\pm$0.39 & 0.68 & N/A & Offline & 47 \\
ARTalk$^\ddagger$\venue{SIGGRAPH Asia'25} &  8.73$\pm$0.03 & 1.645$\pm$0.003 & 0.476 & 3.07$\pm$0.01 & \textbf{9.07$\pm$0.12} & 2.72 & 0.050 & 4.04\,s & 2725 \\
\rowcolor{lightcyan}
EVATalk-RT$_{\text{\textit{latent-informed}}}$ & 9.20$\pm$0.07 & 1.464$\pm$0.007 & 0.486 & 3.14$\pm$0.04 & 11.43$\pm$0.19 & 4.66 & 0.117 & \textbf{0.34\,s} & 520 \\
\rowcolor{lightcyan}
EVATalk$_{\text{\textit{latent-informed}}}$ & \textbf{8.38$\pm$0.06} & \textbf{1.415$\pm$0.011} & \textbf{0.436} &
\textbf{2.88$\pm$0.04} &
10.62$\pm$0.17 & 4.87 &
\textbf{0.136} & 4.19\,s & 169 \\
\hline
\end{tabular}%
}
\\[2pt]
\end{table*}

\section{Experiments}

\parag{Datasets.} Our main experiments use TFHP~\cite{sun2024diffposetalk}.
We follow the released train/val/test split (459/64/64 subjects, no overlap) and discard the clips shorter than our training length of 16\,s (15 training clips and 1 test clip).
This leaves 860/118/119 clips.
On VOCASET~\cite{VOCA2019}, we use the 8/2/2 subject split of VOCA and
FaceFormer: we train on all sentences of the training subjects, and test on the standard test set
(sentences 21--40 of the test subjects).
We train or score all baselines on the same splits.

\parag{Implementation details.} We implement our method in PyTorch.
We train all models with AdamW at a learning rate of $10^{-4}$ and a batch size of 64 for 50k iterations, which takes $\approx$72 hours on a single NVIDIA A40.
\Cref{sec:supp_vocaset} gives the VOCASET configuration.
All hyperparameters, including the matched-diversity $\tau$ of each ablation, are selected on the validation set.

\parag{Baselines.} On TFHP, we compare against ARTalk~\cite{Chu2025ARTalkS3}, DiffPoseTalk~\cite{sun2024diffposetalk}, StreamingTalker~\cite{yang2026streamingtalker}, and, zero-shot, ScanTalk~\cite{nocentini2024scantalk3dtalkingheads} and UniTalker~\cite{Xiangyu2024unitalker}.
On VOCASET, we additionally compare against FaceFormer~\cite{Fan2021FaceFormerS3}.
\Cref{sec:supp_baselines} gives the implementation details of all baselines.
\begin{table}[t]
\centering
\caption{\textbf{Comparison on VOCASET.} We score all methods against the FLAME fits.
VOCASET contains no head motion, so we do not report head-pose diversity.
LVE is in mm, FDD in $10^{-5}$\,m, and Div.\ Exp.\ in $10^{-4}$\,m.
For stochastic methods, $\pm$ is the standard deviation over 10 runs, each with one sample per sentence.
Latency is measured as in \cref{tab:quant} on VOCASET sentences.
Best results are in \textbf{bold}.}
\label{tab:vocaset}
\vspace{-5pt}
\renewcommand{\arraystretch}{1.15}
\resizebox{\linewidth}{!}{%
\begin{tabular}{l | ccc | c}
\hline
Methods & LVE$\downarrow$ & FDD$\downarrow$ & Div. Exp.$\uparrow$ & Latency$\downarrow$ \\
\hline\hline
FaceFormer$^\ddagger$\venue{CVPR'22} & 5.16 & 4.98 & N/A & Offline \\
ScanTalk\venue{ECCV'24} & 7.71 & 6.27 & N/A & Offline \\
UniTalker\venue{ECCV'24} & 6.63 & 8.84 & N/A & Offline \\
StreamingTalker$^\ddagger$\venue{AAAI'26 Oral} & 5.44$\pm$0.00 & 5.87$\pm$0.00 & 0.05 & Offline \\
ARTalk$^\ddagger$\venue{SIGGRAPH Asia'25} & 5.91$\pm$0.05 & 4.67$\pm$0.05 & 0.98 & 2.03\,s \\
\rowcolor{lightcyan}
EVATalk$_{\text{\textit{latent-informed}}}$ & \textbf{4.83$\pm$0.18} & \textbf{4.49$\pm$0.10} & \textbf{2.85} & \textbf{1.93\,s} \\
\hline
\end{tabular}}
\\[2pt]
{\footnotesize $^\ddagger$Retrained on FLAME meshes with the official schedules.}
\end{table}

\parag{Evaluation protocol.} We measure lip geometry with the lip vertex error (LVE), Lip Vel., and MOD, and perceptual lip readability with the lip-reading feature distance between renders of the generated and ground-truth motion (Lip Read.).
We measure upper-face dynamics with the upper-face dynamics deviation (FDD), and sample diversity separately for expressions (Div.\ Exp.) and head poses (Div.\ HP).
We measure efficiency by latency and FPS on a single NVIDIA RTX 5000 Ada GPU.
\Cref{sec:supp_metrics} defines all metrics.

On TFHP, we give ARTalk, DiffPoseTalk, and our methods the first 100 ground-truth frames (4\,s) of each test clip as motion prefix and style reference, and evaluate all methods on the remaining frames.
ScanTalk, UniTalker, and StreamingTalker take no prefix.
\Cref{sec:supp_prefix} reports results without a prefix (\cref{tab:quant_noprefix}).
On VOCASET, whose sentences are short, we use no prefix and evaluate all frames.

\begin{figure}[t]
\centering
\includegraphics[width=\linewidth]{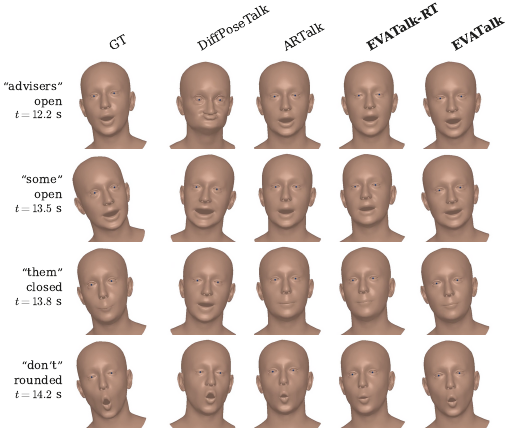}
\caption{\textbf{Qualitative comparison with head pose on TFHP.} Head motion is stochastic, so poses need not match the ground truth.
ARTalk stays near frontal, whereas EVATalk and EVATalk-RT produce varied, natural head poses with accurate lip shapes.}
\label{fig:qual_headpose}
\end{figure}

\subsection{Quantitative evaluation}
\Cref{tab:quant} compares our method with recent state-of-the-art methods on TFHP.
At a diversity similar to the diffusion-based DiffPoseTalk's, EVATalk is best on all lip metrics (LVE, Lip Vel., Lip Read., and MOD) and produces the most diverse head motion.
ARTalk obtains the best upper-face dynamics (FDD 9.07 vs.\ 10.62), though at roughly half the expression diversity and a third of the head-pose diversity.
\Cref{sec:supp_fdd} analyzes FDD in detail.
Without the motion prefix, the methods that use it degrade, and EVATalk still obtains the best lip metrics (\cref{tab:quant_noprefix}).
Compared with ARTalk, EVATalk-RT reduces the latency by 12$\times$ (0.34 vs.\ 4.04\,s).
It still outperforms DiffPoseTalk on every lip metric and on FDD and has the second-best lip velocity and head-pose diversity.
On VOCASET (\cref{tab:vocaset}), EVATalk has the best LVE and FDD, with $\approx$3$\times$ the expression diversity of ARTalk, the most diverse baseline, at  lower latency.

\subsection{Qualitative evaluation}

In \cref{fig:qual_headpose}, EVATalk and EVATalk-RT reproduce both bilabial closures and wide mouth openings, whereas DiffPoseTalk often fails to close the lips.
Both variants also produce varied head poses without compromising lip shapes such as the rounded lips of ``don't'', whereas ARTalk remains close to frontal.
The supplementary videos show more comparisons.

\subsection{Ablation study}

\begin{table}[t]
\centering
\caption{\textbf{Ablation study on TFHP at matched diversity.} Highlighted rows are our final architecture with uniform sampling.
Each model's $\tau$ is chosen on validation to match EVATalk's Div.\ Exp.\ at uniform sampling ($\tau=1$).
Direct regression is a deterministic autoregressive model without latents.
The discrete model remains more diverse than this for every $\tau$ we tried, so we instead raise EVATalk's $\tau$ to match the discrete model's diversity (\textcolor{gray}{gray}).}
\label{tab:ablation}
\setlength{\tabcolsep}{4pt}
\newcommand{\gr}[1]{\textcolor{gray}{#1}}
\resizebox{\linewidth}{!}{%
\begin{tabular}{clccccc}
\toprule
 & Setting & LVE$\downarrow$ & Lip Vel.$\downarrow$ & Lip Read.$\downarrow$ & Div.\ Exp. & Div.\ HP \\
\midrule
 & Direct regression (AR) & 10.63 & 1.516 & 0.505 & N/A & N/A \\
 & Standard prior $\mathcal{N}(0,I)$ & 9.92 & 1.506 & 0.474 & 4.90 & 0.055 \\
\rowcolor{lightcyan}
\cellcolor{white} & EVATalk Learned Prior & 8.51 & 1.439 & 0.438 & 4.78 & 0.084 \\
\cmidrule(l){2-7}
 & \gr{Discrete tokens (BSQ), $\tau{=}1$} & \gr{9.88} & \gr{1.545} & \gr{0.530} & \gr{6.09} & \gr{0.099} \\
\grp{-5}{Latent}
 & \gr{EVATalk at discrete Div.} & \gr{8.94} & \gr{1.535} & \gr{0.448} & \gr{6.04} & \gr{0.123} \\
\midrule
 & 32 & 8.63 & 1.467 & 0.444 & 4.89 & 0.097 \\
\rowcolor{lightcyan}
\cellcolor{white} & 64 & 8.51 & 1.439 & 0.438 & 4.78 & 0.084 \\
 & 128 & 8.87 & 1.514 & 0.466 & 4.79 & 0.080 \\
\grp{-4}{Latent dim}
 & 256 & 8.77 & 1.553 & 0.469 & 4.81 & 0.077 \\
\midrule
 & 1 & 9.19 & 1.600 & 0.486 & 4.84 & 0.086 \\
\rowcolor{lightcyan}
\cellcolor{white} & 5 & 8.51 & 1.439 & 0.438 & 4.78 & 0.084 \\
\grp{-3}{KL weight}
 & 10 & 8.76 & 1.470 & 0.446 & 4.66 & 0.102 \\
\midrule
 & 1 frame / token & 9.47 & 1.521 & 0.478 & 4.78 & 0.080 \\
\rowcolor{lightcyan}
\cellcolor{white}\grp{-2}{Tokens}
 & 4 frames / token & 8.51 & 1.439 & 0.438 & 4.78 & 0.084 \\
\midrule
 & w/o $\mathcal{L}_\text{geom}$ & 9.68 & 1.662 & 0.505 & 4.78 & 0.112 \\
\rowcolor{lightcyan}
\cellcolor{white}\grp{-2}{Loss}
 & w/ $\mathcal{L}_\text{geom}$ & 8.51 & 1.439 & 0.438 & 4.78 & 0.084 \\
\bottomrule
\end{tabular}}
\end{table}

\begin{table}[t]
\centering
\caption{\textbf{Quality, audio encoding, and latency.} All rows use latent-informed sampling with the temperatures of \cref{tab:quant}. Latency and FPS as in \cref{tab:quant}.}

\label{tab:audio}
\setlength{\tabcolsep}{4pt}
\resizebox{\linewidth}{!}{%
\begin{tabular}{lllccc}
\toprule
Variant & Audio encoder & Decoder audio window & Latency$\downarrow$ & LVE$\downarrow$ & FPS$\uparrow$ \\
\midrule
Full decoder attention & wav2vec 2.0 & whole window    & $\le$16\,s & 8.71  & 1356 \\
Lookahead 4 frames     & wav2vec 2.0       & 4-frame lookahead   & 0.34\,s    & 9.45  & 154 \\
\rowcolor{lightcyan}
EVATalk                & wav2vec 2.0       & 100-frame lookahead & 4.19\,s    & 8.38  & 169 \\
\rowcolor{lightcyan}
EVATalk-RT             & Mimi (streaming)  & 4-frame lookahead   & 0.34\,s    & 9.20  & 520 \\
\bottomrule
\end{tabular}}
\end{table}

\parag{ Design choices.}
\Cref{tab:ablation} evaluates our design choices at matched diversity.
Removing or replacing EVATalk latents degrades all lip metrics considerably.
The latents with their learned prior are thus the key component.
The learned prior also structures the latent space.
With a standard prior, only 6 of the 64 latents remain active, and with discrete tokens, motion factors such as head pose are spread over many bits (\cref{supp:latent_analysis}, \cref{fig:factor_map_prior_standard,fig:factor_map_discrete}).
The latent dimension of 64 and the KL weight of 5.0 give the lowest lip error.
Grouping four frames into one token improves all lip metrics over per-frame tokens and reduces the number of autoregressive steps by a factor of four.
Finally, the geometric loss considerably improves lip accuracy.

\parag{Quality and latency.}
\Cref{tab:audio} analyzes the trade-off between lip accuracy and the duration of future audio.
EVATalk (4.16\,s of future audio) achieves the lowest LVE.
Reducing the lookahead to 4 frames (0.32\,s of future audio) increases LVE by 1.07\,mm.
Attending to the whole window does not improve accuracy (8.71), although it requires up to 16\,s of future audio.
With the causal streaming Mimi encoder and the same 4-frame lookahead, EVATalk-RT reaches a lower LVE than the wav2vec~2.0 variant.
 Since wav2vec~2.0 is bidirectional, its features change as new audio arrives, so it must re-encode the audio at every step.
The streaming encoder avoids this re-encoding and makes EVATalk-RT $3.4\times$ faster (520 vs.\ 154 FPS).

\begin{table}[t]
\centering
\caption{\textbf{Latent-informed sampling on TFHP.} Sampling temperatures per latent group, compared with uniform temperatures (top), including the uniform setting matched to our diversity.
Our final setting (highlighted) is selected on the validation set.}
\label{tab:latent_sampling}
\setlength{\tabcolsep}{4pt}
\resizebox{\linewidth}{!}{%
\begin{tabular}{ccccccccc}
\toprule
$\tau_\text{lip}$ & $\tau_\text{head}$ & $\tau_\text{upper}$ & $\tau_\text{rest}$ & LVE$\downarrow$ & Lip Read.$\downarrow$ & FDD$\downarrow$ & Div.\ Exp.$\uparrow$ & Div.\ HP$\uparrow$ \\
\midrule
1.0  & 1.0  & 1.0  & 1.0  & 8.51 & 0.438 & 11.36 & 4.78 & 0.084 \\
1.03 & 1.03 & 1.03 & 1.03 & 8.52 & 0.439 & 11.16 & 4.90 & 0.087 \\
\midrule
0.0  & 1.5  & 1.0  & 1.0  & 8.34 & 0.436 & 10.68 & 4.74 & 0.136 \\
0.5  & 1.0  & 1.5  & 1.0  & 8.31 & 0.438 & 11.07 & 4.79 & 0.085 \\
\rowcolor{lightcyan}
0.5  & 1.5  & 1.0  & 1.0  & 8.38 & 0.436 & 10.62 & 4.87 & 0.136 \\
\bottomrule
\end{tabular}}
\end{table}

\subsection{Latent-informed sampling}
\label{sec:latent-informed}

We use the structure of \cref{fig:factor_map} to set the sampling temperature per group of latents (\cref{tab:latent_sampling}), with groups and configuration chosen on the validation set.
Lowering the temperature of the lip latents and raising that of the head latents preserves lip accuracy while increasing head-pose diversity.
At the same expression diversity as uniform sampling, our configuration reduces LVE from 8.52 to 8.38 and FDD from 11.16 to 10.62, and increases Div.\ HP by 56\% (0.087 to 0.136).
The audio largely determines the lip latents.
Audio conditioning roughly halves the prior's standard deviation for the lip latents, but changes it far less for the head and upper-face latents (\cref{tab:latent_audio}).

\begin{figure}[t]
\centering
\begin{subfigure}{\linewidth}
  \centering
  \includegraphics[width=\linewidth]{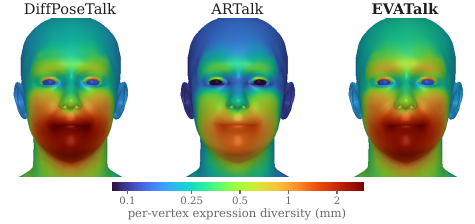}
  \caption{Expression diversity (\textbf{\color{BrickRed}red}: higher diversity).}
\end{subfigure}\\[4pt]
\begin{subfigure}{\linewidth}
  \centering
  \includegraphics[width=\linewidth]{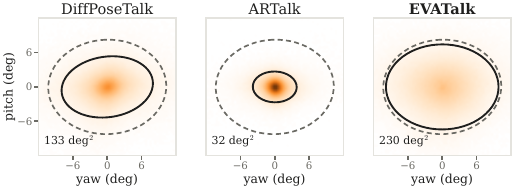}
  \caption{Head-pose diversity.}
\end{subfigure}
\caption{\textbf{Expression and head-pose diversity.} Methods at the settings of \cref{tab:quant}.
(a) Per-vertex expression diversity on the neutral face, log color scale.
(b) Yaw and pitch of 10 samples relative to their per-frame mean, pooled over all 119 test clips.
Solid ellipse (\solidellipse): 95\% of the samples, area printed.
Dashed ellipse (\dashedellipse): ground-truth head motion around its clip mean for reference.}
\label{fig:diversity}
\end{figure}

\subsection{Diversity analysis}

\Cref{fig:diversity} compares the diversity of the methods at the settings of \cref{tab:quant}.
EVATalk and DiffPoseTalk reach the same overall expression diversity, but EVATalk places less of it on the lips (2.46 vs.\ 2.68\,mm) and more on the upper face (0.41 vs.\ 0.37\,mm).
Speech constrains the lip motion, whereas upper-face motion can vary freely.
ARTalk's samples vary much less.
 EVATalk's samples also cover the widest range of head poses, with a 95\% ellipse area of 230\,deg$^2$ against 133\,deg$^2$ for DiffPoseTalk and 32\,deg$^2$ for ARTalk.
This area is comparable to that of the ground-truth head motion around the clip mean (267\,deg$^2$).

\subsection{Applications}
\begin{figure}[t]
  \centering
  \includegraphics[width=\columnwidth]{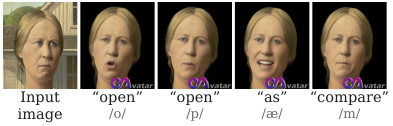}
  \caption{\textbf{Application: driving a photorealistic avatar.} EVATalk's FLAME motion animates a one-shot Gaussian avatar~\cite{chu2024gagavatar} built from a single input image.}
  \label{fig:avatar_app}
\end{figure}
EVATalk outputs standard FLAME parameters and can thus drive any FLAME-based renderer.
In \cref{fig:avatar_app}, we animate GAGAvatar~\cite{chu2024gagavatar}, a one-shot Gaussian avatar built from a single image, directly from speech.

\subsection{Limitations}
EVATalk's head motion follows the acoustics of speech, not its meaning, so it cannot make semantic gestures such as nodding in agreement.
 Speaker style comes from a short motion prefix, and overlapping windows carry it forward, so our motion may miss abrupt emotional changes within a clip.
Finally, EVATalk's mean FDD is above ARTalk's, although its best samples per clip match ARTalk's best (\cref{sec:supp_fdd}, \cref{tab:fdd_best}).
Conditioning on text semantics and explicit emotion control are promising directions.

\section{Conclusion}
We presented EVATalk, which generates accurate and diverse speech-driven 3D facial animation by sampling continuous latents from a learned, audio-conditioned autoregressive prior.
 Part of its latent space separates lip, upper-face, and head motion, which enables \emph{latent-informed sampling}.
Our experiments show that EVATalk improves the trade-off between lip accuracy and motion diversity, and our streaming variant, EVATalk-RT, takes a step toward low-latency generation for interactive applications.

\paragraph{Ethics Statement}
Our method can synthesize highly realistic talking head sequences and therefore carries a risk of misuse, such as deepfake creation. We strongly advocate watermarking or clearly labeling all generated content as synthetic, and we are committed to supporting deepfake detection research. We further encourage collaboration among researchers, developers, and policymakers to prevent the misuse of synthetic video technologies.

\clearpage
\paragraph{LLM Usage Statement}
In this work, we used Claude Code from Anthropic to implement methods and orchestrate experiments, following author-written specifications and iterative instructions.
We have not used generative AI tools to develop the conceptual framework of this work or to formulate or prove mathematical claims.
We also used Claude Code to create the scripts that build the figures and tables (under careful supervision), to edit parts of the paper, and to search the literature.
For the writing, the authors first wrote detailed outlines, used Claude Code to turn them into prose, and then revised the text manually over several iterations.
We have reviewed all AI-assisted work and take responsibility for the final content of this work, including all text, claims, and artifacts produced with the aid of generative AI.
{
    \small
    \bibliographystyle{ieeenat_fullname}
    \bibliography{main}

@String(CVPR  = {CVPR})

@String(ICCV  = {ICCV})

@String(ECCV  = {ECCV})

@String(NIPS  = {NeurIPS})

@String(TVCG  = {IEEE TVCG})

@String(TMM   =	{IEEE TMM})

@String(ICME  =	{ICME})

@String(ICASSP=	{ICASSP})

@String(IJCAI = {IJCAI})

@String(AAAI = {AAAI})

@String(CSVT = {IEEE TCSVT})

@String(ICML   = {ICML})

@String(THREEDV = {3DV})

@String(WACV   = {WACV})

@String(SIGGRAPH = {SIGGRAPH})

@String(SIGGRAPHASIA = {SIGGRAPH Asia})

@article{Karras2017AudiodrivenFA,
  title={Audio-driven facial animation by joint end-to-end learning of pose and emotion},
  author={Tero Karras and Timo Aila and Samuli Laine and Antti Herva and Jaakko Lehtinen},
  journal = {ACM TOG},
  year={2017},
  number  = {4},
  volume={36},
  pages={1--12}
}

@inproceedings{VOCA2019,
    title = {Capture, Learning, and Synthesis of {3D} Speaking Styles},
    author = {Cudeiro, Daniel and Bolkart, Timo and Laidlaw, Cassidy and Ranjan, Anurag and Black, Michael J.},
    booktitle = CVPR,
    year = {2019}
}

@inproceedings{Fan2021FaceFormerS3,
  title={FaceFormer: Speech-Driven 3D Facial Animation with Transformers},
  author={Yingruo Fan and Zhaojiang Lin and Jun Saito and Wenping Wang and Taku Komura},
  booktitle = CVPR,
  year = {2022}
}

@inproceedings{xing2023codetalker,
  title={Codetalker: Speech-driven 3d facial animation with discrete motion prior},
  author={Xing, Jinbo and Xia, Menghan and Zhang, Yuechen and Cun, Xiaodong and Wang, Jue and Wong, Tien-Tsin},
  booktitle = CVPR,
  year={2023}
}

@inproceedings{Thambiraja2023Imitator,
    author    = {Thambiraja, Balamurugan and Habibie, Ikhsanul and Aliakbarian, Sadegh and Cosker, Darren and Theobalt, Christian and Thies, Justus},
    title     = {Imitator: Personalized Speech-driven 3D Facial Animation},
    booktitle = ICCV,
    year      = {2023}
}

@inproceedings{peng2023emotalk,
    title={EmoTalk: Speech-Driven Emotional Disentanglement for 3D Face Animation},
    author={Ziqiao Peng and Haoyu Wu and Zhenbo Song and Hao Xu and Xiangyu Zhu and Jun He and Hongyan Liu and Zhaoxin Fan},
    booktitle=ICCV,
    year={2023}
  }

@inproceedings{nocentini2024scantalk3dtalkingheads,
    title = {ScanTalk: 3D Talking Heads from Unregistered Scans},
    author = {Federico Nocentini and Thomas Besnier and Claudio Ferrari and Sylvain Arguillere and Stefano Berretti and Mohamed Daoudi},
    booktitle = ECCV,
    year = {2024}
  }

@inproceedings{Xiangyu2024unitalker,
    author = {Fan, Xiangyu and Li, Jiaqi and Lin, Zhiqian and Xiao, Weiye and Yang, Lei},
    title = {UniTalker: Scaling up Audio-Driven 3D Facial Animation through A Unified Model},
    year = {2024},
    booktitle = ECCV
}

@inproceedings{FaceDiffuser2023,
author = {Stan, Stefan and Haque, Kazi Injamamul and Yumak, Zerrin},
title = {FaceDiffuser: Speech-Driven 3D Facial Animation Synthesis Using Diffusion},
year = {2023},
booktitle = {MIG}
}

@INPROCEEDINGS{diffspeaker2025,
  author={Zhiyuan Ma and Xiangyu Zhu and Guojun Qi and Chen Qian and Zhaoxiang Zhang and Zhen Lei},
  booktitle={IJCB},
  title={DiffSpeaker: Speech-Driven 3D Facial Animation with Diffusion Transformer},
  year={2025}
}

@article{sun2024diffposetalk,
  title={DiffPoseTalk: Speech-Driven Stylistic 3D Facial Animation and Head Pose Generation via Diffusion Models},
  author={Sun, Zhiyao and Lv, Tian and Ye, Sheng and Lin, Matthieu and Sheng, Jenny and Wen, Yu-Hui and Yu, Minjing and Liu, Yong-Jin},
  journal = {ACM TOG},
  doi={10.1145/3658221},
  volume={43},
  number={4},
  articleno={46},
  numpages={9},
  year={2024},
  publisher={ACM New York, NY, USA}
}

@inproceedings{Richard2021MeshTalk3F,
  title={MeshTalk: 3D Face Animation from Speech using Cross-Modality Disentanglement},
  author={Alexander Richard and Michael Zollh{\"o}fer and Yandong Wen and Fernando De la Torre and Yaser Sheikh},
  booktitle=ICCV,
  year={2021}
}

@inproceedings{Chu2025ARTalkS3,
  title={ARTalk: Speech-Driven 3D Head Animation via Autoregressive Model},
  author={Xuangeng Chu and Nabarun Goswami and Ziteng Cui and Hanqin Wang and Tatsuya Harada},
  booktitle=SIGGRAPHASIA,
  year={2025}
}

@inproceedings{Pham2018,
author = {Pham, Hai Xuan and Wang, Yuting and Pavlovic, Vladimir},
title = {End-to-end Learning for 3D Facial Animation from Speech},
year = {2018},
booktitle = {ICMI}
}

@article{yang2018visemenet,
author = {Zhou, Yang and Xu, Zhan and Landreth, Chris and Kalogerakis, Evangelos and Maji, Subhransu and Singh, Karan},
title = {Visemenet: audio-driven animator-centric speech animation},
year = {2018},
issue_date = {August 2018},
publisher = {Association for Computing Machinery},
address = {New York, NY, USA},
volume = {37},
number = {4},
issn = {0730-0301},
url = {https://doi.org/10.1145/3197517.3201292},
doi = {10.1145/3197517.3201292},
journal = {ACM TOG},
month = jul,
articleno = {161},
numpages = {10}
}

@inproceedings{richard2020audiogazedrivenfacialanimation,
      title={Audio- and Gaze-driven Facial Animation of Codec Avatars},
      author={Alexander Richard and Colin Lea and Shugao Ma and Juergen Gall and Fernando De la Torre and Yaser Sheikh},
      year={2021},
      booktitle=WACV
}

@article{Fan2022joint,
author = {Fan, Yingruo and Lin, Zhaojiang and Saito, Jun and Wang, Wenping and Komura, Taku},
title = {Joint Audio-Text Model for Expressive Speech-Driven 3D Facial Animation},
year = {2022},
issue_date = {May 2022},
publisher = {Association for Computing Machinery},
address = {New York, NY, USA},
volume = {5},
number = {1},
url = {https://doi.org/10.1145/3522615},
doi = {10.1145/3522615},
journal = {Proceedings of the ACM on Computer Graphics and Interactive Techniques},
month = may,
articleno = {16},
numpages = {15}
}

@article{wang20213dtalkemolearningsynthesize3d,
      title={3D-TalkEmo: Learning to Synthesize 3D Emotional Talking Head},
      author={Qianyun Wang and Zhenfeng Fan and Shihong Xia},
      year={2021},
      journal = {arXiv preprint arXiv:2104.12051}
}

@inproceedings{blanz1999morphable,
  title={A morphable model for the synthesis of 3D faces},
  author={Blanz, Volker and Vetter, Thomas},
  booktitle=SIGGRAPH,
  year={1999}
}

@inproceedings{peng2023selftalk,
        title={SelfTalk: A Self-Supervised Commutative Training Diagram to Comprehend 3D Talking Faces},
        author={Ziqiao Peng and Yihao Luo and Yue Shi and Hao Xu and Xiangyu Zhu and Hongyan Liu and Jun He and Zhaoxin Fan},
        booktitle={ACM MM},
        year={2023}
      }

@article{Chu2023CorrTalkCB,
  title={CorrTalk: Correlation Between Hierarchical Speech and Facial Activity Variances for 3D Animation},
  author={Zhaojie Chu and Kai-Ling Guo and Xiao-Fen Xing and Yilin Lan and Bo-Lun Cai and Xiang-Min Xu},
  journal=CSVT,
  year={2024},
  volume={34},
  pages={8953-8965}
}

@article{zhuang2025learn2talk,
  title={Learn2Talk: 3D Talking Face Learns from 2D Talking Face},
  author={Zhuang, Yixiang and Cheng, Baoping and Cheng, Yao and Jin, Yuntao and Liu, Renshuai and Li, Chengyang and Cheng, Xuan and Liao, Jing and Lin, Juncong},
  journal=TVCG,
  volume={31},
  number={9},
  pages={5829--5841},
  year={2025},
  doi={10.1109/TVCG.2024.3476275}
}

@article{han2024pmmtalk,
  title={PMMTalk: Speech-Driven 3D Facial Animation from Complementary Pseudo Multi-modal Features},
  author={Han, Tianshun and Gui, Shengnan and Huang, Yiqing and Li, Baihui and Liu, Lijian and Zhou, Benjia and Jiang, Ning and Lu, Quan and Zhi, Ruicong and Liang, Yanyan and Zhang, Du and Wan, Jun},
  journal=TMM,
  year={2024},
  publisher={IEEE},
  doi={10.1109/TMM.2024.3521701}
}

@article{jafari2026jambatalk,
  author    = {Jafari, Farzaneh and Berretti, Stefano and Basu, Anup},
  title     = {JambaTalk: Speech-driven {3D} Talking Head Generation based on a Hybrid Transformer-Mamba Model},
  journal   = {ACM Transactions on Multimedia Computing, Communications, and Applications},
  year      = {2026},
  doi       = {10.1145/3793196},
  url       = {https://acm.org}
}

@article{chai2024personalized,
  author={Chai, Yujin and Shao, Tianjia and Weng, Yanlin and Zhou, Kun},
  journal=TVCG,
  title={Personalized audio-driven 3d facial animation via style-content disentanglement},
  year={2024},
  volume={30},
  number={3},
  pages={1803-1820},
  doi={10.1109/TVCG.2022.3230541}
}

@inproceedings{EMOTE:2023,
  title     = {Emotional Speech-Driven Animation with Content-Emotion Disentanglement},
  author    = {Dan\v{e}\v{c}ek, Radek and Chhatre, Kiran and Tripathi, Shashank and Wen, Yandong and Black, Michael J. and Bolkart, Timo},
  booktitle = SIGGRAPHASIA,
  year      = {2023},
  doi       = {10.1145/3610548.3618183}
}

@inproceedings{
      thambiraja2025diface,
      title={3Di{FACE}: Synthesizing and Editing Holistic 3D Facial Animation},
      author={Balamurugan Thambiraja and Malte Prinzler and Sadegh Aliakbarian and Darren Cosker and Justus Thies},
      booktitle=THREEDV,
      year={2025}
}

@inproceedings{chen2025diffusiontalker,
  title={DiffusionTalker: Efficient and Compact Speech-Driven 3D Talking Head via Personalizer-Guided Distillation},
  author={Chen, Peng and Wei, Xiaobao and Lu, Ming and Chen, Hui and Tian, Feng},
  booktitle=ICME,
  year={2025}
}

@inproceedings{aneja2023facetalk,
      author={Shivangi Aneja and Justus Thies and Angela Dai and Matthias Nießner},
      title={FaceTalk: Audio-Driven Motion Diffusion for Neural Parametric Head Models},
      booktitle = CVPR,
      year={2024}
}

@inproceedings{Lin2025GLDiTalker,
  title     = {GLDiTalker: Speech-Driven 3D Facial Animation with Graph Latent Diffusion Transformer},
  author    = {Yihong Lin and Zhaoxin Fan and Xianjia Wu and Lingyu Xiong and Xiandong Li and Wenxiong Kang and Liang Peng and Songju Lei and Huang Xu},
  booktitle = IJCAI,
  year      = {2025}
}

@inproceedings{Zhao2024Media2Face,
  author    = {Zhao, Qingcheng and Long, Pengyu and Zhang, Qixuan and Qin, Dafei and Liang, Han and Zhang, Longwen and Zhang, Yingliang and Yu, Jingyi and Xu, Lan},
  title     = {Media2Face: Co-speech Facial Animation Generation With Multi-Modality Guidance},
  booktitle = SIGGRAPH,
  year      = {2024}
}

@inproceedings{yang2026streamingtalker,
  title={StreamingTalker: Audio-driven 3D Facial Animation with Autoregressive Diffusion Model},
  author={Yang, Yifan and Cen, Zhi and Peng, Sida and Chen, Xiangwei and Deng, Yifu and Zhu, Xinyu and Jia, Fan and Zhou, Xiaowei and Bao, Hujun},
  booktitle=AAAI,
  year={2026}
}

@article{shiohara2026empirical,
  title={Empirical Variational Autoencoder},
  author={Kaede Shiohara},
  journal = {arXiv preprint arXiv:2610.06545},
  year={2026}
}

@article{FLAME:SiggraphAsia2017,
  title = {Learning a model of facial shape and expression from {4D} scans},
  author = {Li, Tianye and Bolkart, Timo and Black, Michael J. and Li, Hao and Romero, Javier},
  journal = {ACM TOG},
  volume = {36},
  number = {6},
  year = {2017},
  pages = {194:1--194:17},
  url = {https://doi.org/10.1145/3130800.3130813}
}

@article{kingma2014auto,
  title     = {Auto-Encoding Variational Bayes},
  author    = {Kingma, Diederik P and Welling, Max},
  journal = {arXiv preprint arXiv:1312.6114},
  year      = {2013}
}

@article{Graves2013GeneratingSW,
  title={Generating Sequences With Recurrent Neural Networks},
  author={Alex Graves},
  journal = {arXiv preprint arXiv:1308.0850},
  year={2013}
}

@inproceedings{tschannen2024givt,
  title={GIVT: Generative Infinite-Vocabulary Transformers},
  author={Tschannen, Michael and Eastwood, Cian and Mentzer, Fabian},
  booktitle=ECCV,
  year={2024}
}

@inproceedings{babu22_interspeech,
  author    = {Arun Babu and Changhan Wang and Andros Tjandra and Kushal Lakhotia and Qiantong Xu and Naman Goyal and Kritika Singh and Patrick von Platen and Yatharth Saraf and Juan Pino and Alexei Baevski and Alexis Conneau and Michael Auli},
  title     = {{XLS-R: Self-supervised Cross-lingual Speech Representation Learning at Scale}},
  booktitle = {Interspeech},
  year      = {2022}
}

@inproceedings{baevski2020wav2vec,
  title     = {wav2vec 2.0: A framework for self-supervised learning of speech representations},
  author    = {Baevski, Alexei and Zhou, Yuhao and Mohamed, Abdelrahman and Auli, Michael},
  booktitle = NIPS,
  year      = {2020}
}

@article{defossez2024moshi,
  title={Moshi: a speech-text foundation model for real-time dialogue},
  author={D{\'e}fossez, Alexandre and Mazar{\'e}, Laurent and Orsini, Manu and Royer, Am{\'e}lie and P{\'e}rez, Patrick and J{\'e}gou, Herv{\'e} and Grave, Edouard and Zeghidour, Neil},
  journal = {arXiv preprint arXiv:2410.00037},
  year={2024}
}

@article{su2021roformer,
  title={RoFormer: Enhanced Transformer with Rotary Position Embedding},
  author={Su, Jianlin and Ahmed, Murtadha and Lu, Yu and Pan, Shengfeng and Bo, Wen and Liu, Yunfeng},
  journal={Neurocomputing},
  year={2024}
}

@inproceedings{ma2021dctcn,
  title     = {Lip-reading with Densely Connected Temporal Convolutional Networks},
  author    = {Ma, Pingchuan and Wang, Yujiang and Shen, Jie and Petridis, Stavros and Pantic, Maja},
  booktitle = WACV,
  year      = {2021}
}

@inproceedings{ma2022training,
  title     = {Training Strategies for Improved Lip-reading},
  author    = {Ma, Pingchuan and Wang, Yujiang and Petridis, Stavros and Shen, Jie and Pantic, Maja},
  booktitle = ICASSP,
  year      = {2022}
}

@inproceedings{chu2024gagavatar,
    title={Generalizable and Animatable Gaussian Head Avatar},
    author={Xuangeng Chu and Tatsuya Harada},
    booktitle=NIPS,
    year={2024}
}

@inproceedings{chung2015vrnn,
  title     = {A Recurrent Latent Variable Model for Sequential Data},
  author    = {Junyoung Chung and Kyle Kastner and Laurent Dinh and Kratarth Goel and Aaron Courville and Yoshua Bengio},
  booktitle = NIPS,
  year      = {2015}
}

@article{krishnan2015dkf,
  title     = {Deep {Kalman} Filters},
  author    = {Rahul G. Krishnan and Uri Shalit and David Sontag},
  journal   = {arXiv preprint arXiv:1511.05121},
  year      = {2015}
}

@inproceedings{krishnan2017dmm,
  title     = {Structured Inference Networks for Nonlinear State Space Models},
  author    = {Rahul G. Krishnan and Uri Shalit and David Sontag},
  booktitle = AAAI,
  year      = {2017}
}

@inproceedings{denton2018svg,
  title     = {Stochastic Video Generation with a Learned Prior},
  author    = {Emily Denton and Rob Fergus},
  booktitle = ICML,
  year      = {2018}
}

@inproceedings{hafner2019planet,
  title     = {Learning Latent Dynamics for Planning from Pixels},
  author    = {Danijar Hafner and Timothy Lillicrap and Ian Fischer and Ruben Villegas and David Ha and Honglak Lee and James Davidson},
  booktitle = ICML,
  year      = {2019}
}

@article{bie2022hitdvae,
  title     = {{HiT-DVAE:} Human Motion Generation via Hierarchical {Transformer} Dynamical {VAE}},
  author    = {Xiaoyu Bie and Wen Guo and Simon Leglaive and Lauren Girin and Francesc Moreno-Noguer and Xavier Alameda-Pineda},
  journal   = {arXiv preprint arXiv:2204.01565},
  year      = {2022}
}

@inproceedings{danecek2025thunder,
  title     = {Supervising {3D} Talking Head Avatars with {Analysis-by-Audio-Synthesis}},
  author    = {Radek Daněček and Carolin Schmitt and Senya Polikovsky and Michael J. Black},
  booktitle = THREEDV,
  year      = {2026}
}

@inproceedings{chen2022transdreamer,
  title     = {{TransDreamer:} Reinforcement Learning with {Transformer} World Models},
  author    = {Chang Chen and Jaesik Yoon and Yi-Fu Wu and Sungjin Ahn},
  booktitle = {Deep RL Workshop NeurIPS},
  year      = {2021}
}
}

\clearpage
\maketitlesupplementary
\appendix

\section{VOCASET configuration}
\label{sec:supp_vocaset}
We adapt our model (\cref{sec:method}) to the shorter VOCASET sentences and train it from scratch.
We resample the FLAME fits from 60 to 25 fps and operate on windows of $T=24$ tokens (96 frames), each token covering 0.16\,s of motion.
 We partition the tokens into blocks of 12 tokens (1.92\,s).
The block-causal encoder attends to the motion and audio of the current and earlier blocks only.
The decoder keeps causal self-attention over the window.
However, we restrict each token's audio cross-attention to its own block and compute the wav2vec~2.0 features independently per block.
With this, no frame depends on audio beyond the end of its block.
During inference, the first window is generated from audio alone, without a motion prefix.
Each subsequent window shifts by one block and continues autoregressively from the last block (12 tokens) of the previous window.
We train with batch size 64 and learning rate $10^{-4}$ and evaluate the model after 10k iterations, as for ARTalk on VOCASET.
 For latent-informed sampling, we select the per-group temperatures on the validation set.

\section{Training objective}
\label{sec:supp_losses}

\begin{table}[h]
\centering
\caption{\textbf{Loss weights.} Vertices in mm, rotations in rad.}
\label{tab:supp_w}
\setlength{\tabcolsep}{2.5pt}
\small
\begin{tabular}{cccccccccccc}
\toprule
$\lambda_\text{KL}$ & $\lambda_\text{rec}$ & $\lambda_\text{pose}$ & $\lambda_\text{hm}$ & $\lambda_\text{hv}$ & $\lambda_\text{hs}$ & $\lambda_\text{m}$ & $\lambda_\text{l}$ & $\lambda_\text{mv}$ & $\lambda_\text{ms}$ & $\lambda_\text{us}$ & $\lambda_\text{uv}$ \\
\midrule
5 & 1 & 8 & 0.02 & 500 & 20 & 2 & 0.1 & 10 & 0.1 & 0.2 & 0.2 \\
\bottomrule
\end{tabular}
\end{table}

We minimize $\mathcal{L}=\lambda_\text{KL}\mathcal{L}_\text{KL}+\mathcal{L}_\text{rec}+\mathcal{L}_\text{head}+\mathcal{L}_\text{mesh}+\mathcal{L}_\text{upper}$ with the weights of \cref{tab:supp_w}, fixed for all models.
Each term is a mean over frames, vertices, and dimensions.
For frame $k$, $\hat m_k$ is the predicted motion, $r_k\in\mathbb{R}^3$ its head rotation, and $V_k$ its vertices in mm, computed without head rotation.
For any per-frame quantity $y_k$, we write $\Delta y_k = y_{k+1} - y_k$ and $\Delta^2 y_k = \Delta y_{k+1} - \Delta y_k$.

\parag{KL and reconstruction.} $\mathcal{L}_\text{KL}=D_\text{KL}(q_t\,\|\,p_t)$ in closed form, averaged over tokens $t$ and latent dimensions.
The reconstruction term is an L1 loss with extra weight on the head and jaw rotation $\rho_k$:
\begin{equation}
\mathcal{L}_\text{rec}=\lambda_\text{rec}\|\hat m_k-m_k\|_1+\lambda_\text{pose}\|\hat\rho_k-\rho_k\|_1 .
\end{equation}

\parag{Head.} We measure the rotation error by how far it moves the template vertices $\bar V$ (relative to the neck joint), together with velocity and smoothness:
\begin{equation}
\begin{aligned}
\mathcal{L}_\text{head}={}&\lambda_\text{hm}\big\|\big(R(\hat r_k)-R(r_k)\big)\bar V\big\|_2^2\\
&+\lambda_\text{hv}\|\Delta\hat r_k-\Delta r_k\|_2^2+\lambda_\text{hs}\|\Delta^2\hat r_k\|_2^2 .
\end{aligned}
\end{equation}

\parag{Mesh.} With the lip vertices $V^\text{lip}$,
\begin{equation}
\begin{aligned}
\mathcal{L}_\text{mesh}={}&\lambda_\text{m}\|\hat V_k-V_k\|_2^2+\lambda_\text{l}\|\hat V^\text{lip}_k-V^\text{lip}_k\|_2^2\\
&+\lambda_\text{mv}\|\Delta\hat V_k-\Delta V_k\|_2^2+\lambda_\text{ms}\|\Delta^2\hat V_k\|_2^2 .
\end{aligned}
\end{equation}
Both smoothness terms penalize the predicted acceleration only.

\parag{Upper face.} On the upper-face vertices (forehead, brows, eyes) $\mathcal{U}$, we match two statistics of each clip: the temporal standard deviation $s_v\in\mathbb{R}^3$ (per axis) and the mean speed $\nu_v$.
We compare both as relative errors:
\begin{equation}
\mathcal{L}_\text{upper}=\lambda_\text{us}\frac{\sum_{v\in\mathcal U}\|\hat s_v-s_v\|_1}{\sum_{v\in\mathcal U}\|s_v\|_1}+\lambda_\text{uv}\frac{\sum_{v\in\mathcal U}|\hat \nu_v-\nu_v|}{\sum_{v\in\mathcal U}\nu_v} .
\end{equation}

\section{Latent analysis}
\label{supp:latent_analysis}
\begin{figure}[t]
    \centering
    \includegraphics[width=\columnwidth]{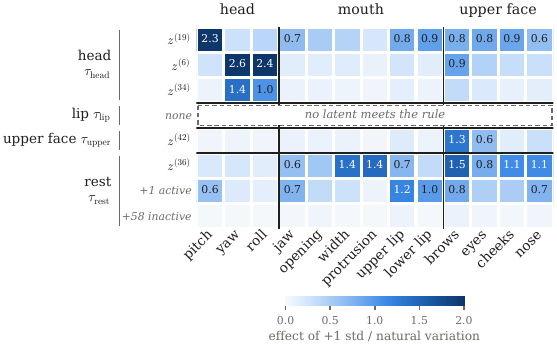}
    \caption{\textbf{Latent factor map of the standard-prior variant.} The learned prior is replaced by $\mathcal{N}(0, I)$, all else unchanged.
    The map is computed and grouped with the same rule (\cref{supp:latent_analysis}) as for EVATalk (\cref{fig:factor_map}).
    Colors are capped at 2; values $\geq 0.6$ are printed in the cells.}
    \label{fig:factor_map_prior_standard}
\end{figure}

\begin{figure}[t]
    \centering
    \includegraphics[width=\columnwidth]{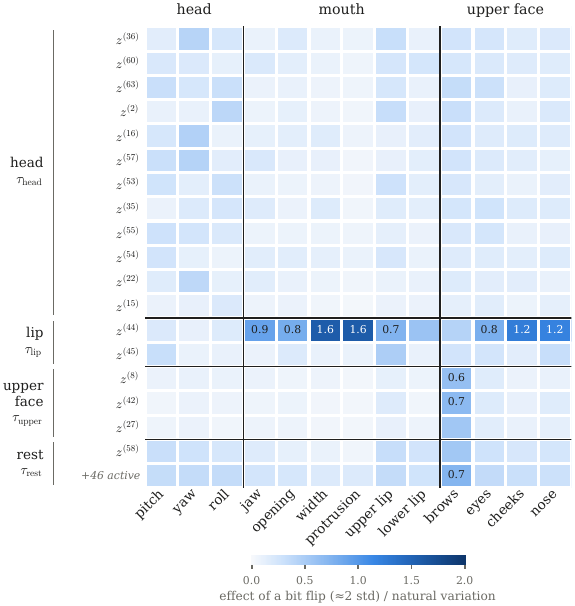}
    \caption{\textbf{Latent factor map of the discrete variant.} The Gaussian posterior and prior are replaced by the binary quantizer of the released ARTalk code~\cite{Chu2025ARTalkS3}, with 64 bits per token, all else unchanged.
    The map is computed and grouped with the same rule (\cref{supp:latent_analysis}) as for EVATalk (\cref{fig:factor_map}).}
    \label{fig:factor_map_discrete}
\end{figure}

\begin{figure}[t]
    \centering
    \includegraphics[width=\columnwidth]{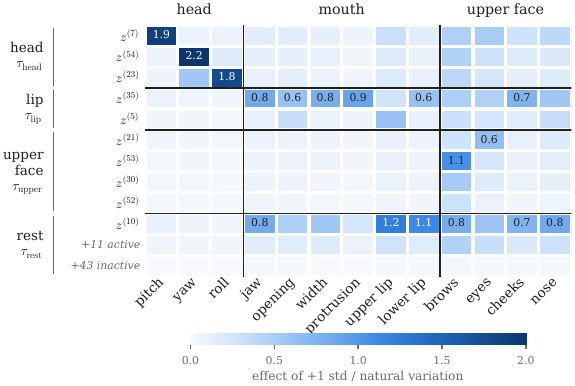}
    \caption{\textbf{Latent factor map of EVATalk-RT.} Computed and grouped with the same rule (\cref{supp:latent_analysis}) as for EVATalk (\cref{fig:factor_map}). Colors are capped at 2; values $\geq 0.6$ are printed in the cells.}
    \label{fig:factor_map_rt}
\end{figure}

\begin{table}[t]
\centering
\caption{\textbf{Audio dependence of latent groups.} Standard deviation predicted by the learned prior, averaged over all tokens of the TFHP test set and over the latents of each group, with the real audio and with the audio zeroed.
The model sees zeroed audio in training, since we zero the audio of 20\% of the clips.}
\label{tab:latent_audio}
\setlength{\tabcolsep}{6pt}
\begin{tabular}{lcc}
\toprule
Latent group & Prior std (audio) & Prior std (no audio) \\
\midrule
Lip        & 0.77 & 1.57 \\
Head       & 0.64 & 0.77 \\
Upper face & 0.82 & 0.88 \\
\bottomrule
\end{tabular}
\end{table}

We analyze the latent space of EVATalk and of two variants that differ only in the latent space: the learned prior replaced by a standard prior $\mathcal{N}(0, I)$, and a discrete latent that replaces the Gaussian posterior with the binary spherical quantizer (BSQ) of the released ARTalk code~\cite{Chu2025ARTalkS3}, with 64 binary codes per token.
Architecture, training data, and all other losses are unchanged, except that we replace the prior loss with the one each latent space requires: the KL divergence to $\mathcal{N}(0, I)$ for the standard prior, and binary cross-entropy on the codes plus the BSQ quantization losses for the discrete latent.

\Cref{fig:factor_map_prior_standard,fig:factor_map_discrete} show the latent factor maps.
With the standard prior, only 6 of the 64 latents are active and the remaining 58 have no noticeable effect.
In addition, no latent meets the lip rule, and the strongest head latent $z^{(19)}$ also changes the mouth and upper face.
In the discrete variant, all 64 bits are active, but each has a small contribution.
Head pose, for instance, is spread over 12 bits.
In contrast, EVATalk has 21 active latents, with dedicated latents for head pose and separate groups that mainly drive the lips and the upper face.
The same structure appears in models trained independently from scratch.
Our streaming variant EVATalk-RT (\cref{fig:factor_map_rt}) and three independently trained architecture ablations (4-frame audio lookahead, full-attention encoder, full-attention decoder) all have 20--21 active latents.
Although the index of each latent differs between models, they all have three latents that together span the head rotation, and separate lip and upper-face groups.

We also analyze the effect of audio on the three latent groups (head, lip, and upper face) in \cref{tab:latent_audio}.
With audio conditioning, the standard deviation of the learned prior decreases by 51\% for the lip latents, but only by 17\% for the head and 7\% for the upper-face latents.
This shows that lip latents are largely determined by the audio, whereas head and upper-face latents are much less so.

\parag{Latent factor map.} We encode clips of $K = 400$ frames, \ie, $T = 100$ tokens, into their posterior means $\mu_{1:T}$, $\mu_t \in \mathbb{R}^{D}$, and decode these to obtain motion $\hat{m}$.
For each latent dimension $d$ separately, we shift it at every token by its standard deviation $s_d$ over all tokens,
\begin{equation}
  \tilde{\mu}^{(d)}_t = \mu_t + s_d\, e_d, \qquad t = 1, \dots, T,
\end{equation}
where $e_d$ is the $d$-th unit vector, and decode $\tilde{\mu}^{(d)}_{1:T}$ to obtain $\hat{m}^{(d)}$.
For the discrete latent, where a shifted value is not a valid code, we instead flip bit $d$ at every token.

We measure the change on 13 interpretable facial factors $f_r$: head pitch, yaw, and roll, jaw rotation, mouth opening, mouth width, lip protrusion, upper- and lower-lip height, brow raise, and the displacement of the eye, cheek, and nose regions.
We define the regions around the FLAME landmarks and compute vertex factors without head pose.
The effect of latent $d$ on factor $r$ is the RMS change over frames, normalized by the natural variation of the factor in the ground truth $m$:
\begin{equation}
  \hat{E}_{d,r} =
  \frac{\operatorname{RMS}_{k}\bigl(f_r(\hat{m}^{(d)}) - f_r(\hat{m})\bigr)}
       {\operatorname{std}_{k}\bigl(f_r(m)\bigr)} ,
\end{equation}
where $k = 1, \dots, K$ indexes frames, $m$ is the ground-truth motion, and the numerator and denominator are each averaged over the test clips.
A value of 1 means that the latent changes the factor as much as it naturally varies.
The factor map shows $\hat{E}_{d,r}$.
A latent is \emph{active} if its total effect $S_d = \sum_r \hat{E}_{d,r}$ exceeds 5\% of the largest among all latents.
For \emph{latent-informed sampling}, we assign each active latent to the group (head, lip, or upper face) of its dominant factor $\arg\max_r \hat{E}_{d,r}$ if it mainly affects that group, which limits how much a group's temperature leaks into other regions.
A head latent needs no further condition.
An upper-face latent must have a selectivity $\max_r \hat{E}_{d,r} / S_d \geq 0.35$.
A lip latent must change the lips at least $1.5\times$ as much as the brows and eyes.
We do not use selectivity for lip latents, because a lip change always moves several lip factors together, which keeps selectivity low.
All other latents are sampled at the base temperature ($\tau=1$).
We determine the groups on the validation set.

\section{Motion prefix ablation}
\label{sec:supp_prefix}
\begin{table*}[t]
\centering
\caption{\textbf{Quantitative comparison on TFHP without motion prefix.} Sampling settings, units, and metrics as in \cref{tab:quant}.
Latency and FPS as in \cref{tab:quant}.
Best results are in \textbf{bold}.
``$^\ddagger$'': retrained on TFHP with the official schedule.}
\label{tab:quant_noprefix}
\renewcommand{\arraystretch}{1.15}
\resizebox{\textwidth}{!}{%
\begin{tabular}{l | ccccc | cc | cc}
\hline
Methods & LVE$\downarrow$ & Lip Vel.$\downarrow$ & Lip Read.$\downarrow$ & MOD$\downarrow$ & FDD$\downarrow$ & Div. Exp.$\uparrow$ & Div. HP$\uparrow$ & Latency$\downarrow$ & FPS$\uparrow$  \\
\hline\hline
ScanTalk\venue{ECCV'24} & 12.95 & 1.887 & 0.673 & 4.38 & 19.33 & N/A & N/A & Offline & 391 \\
UniTalker\venue{ECCV'24} & 12.73 & 1.685 & 0.563 & 4.63 & 17.56 & N/A & N/A & Offline & \textbf{6604} \\
DiffPoseTalk\venue{SIGGRAPH'24} & 11.74$\pm$0.06 & 1.791$\pm$0.005 & 0.519 & 3.78$\pm$0.02 & 13.74$\pm$0.48 & 6.38 & 0.162 & Offline & 91 \\
StreamingTalker$^\ddagger$\venue{AAAI'26 Oral} & 12.14$\pm$0.17 & 1.615$\pm$0.017 & 0.631 & 3.75$\pm$0.05 & 24.61$\pm$0.39 & 0.68 & N/A & Offline & 47 \\
ARTalk$^\ddagger$\venue{SIGGRAPH Asia'25} & 11.57$\pm$0.23 & 1.659$\pm$0.026 & 0.514 & 3.69$\pm$0.06 & \textbf{11.62$\pm$0.29} & \textbf{8.67} & 0.121 & 4.04\,s & 2725 \\
\rowcolor{lightcyan}
EVATalk-RT$_{\text{\textit{latent-informed}}}$ & 11.45$\pm$0.14 & 1.607$\pm$0.020 & 0.548 & 3.72$\pm$0.08 & 12.21$\pm$0.25 & 8.58 & 0.161 & \textbf{0.34\,s} & 520 \\
\rowcolor{lightcyan}
EVATalk$_{\text{\textit{latent-informed}}}$ & \textbf{11.06$\pm$0.13} & \textbf{1.597$\pm$0.014} & \textbf{0.500} &
\textbf{3.66$\pm$0.06} &
11.74$\pm$0.43 & 8.42 &
\textbf{0.172} & 4.19\,s & 169 \\
\hline
\end{tabular}%
}
\end{table*}
In our main experiments (\cref{tab:quant}), our methods, ARTalk, and DiffPoseTalk receive the first 100 ground-truth frames (4\,s) of each test clip, which serve as both motion prefix and style reference.
 We evaluate all methods on the frames after these first 100.
In \cref{tab:quant_noprefix}, we evaluate all methods without any prefix.
The methods that use the prefix degrade without it, and EVATalk still achieves the best lip metrics.
ARTalk's expression diversity rises to a level comparable to ours, but our head-pose diversity remains higher.

\begin{table}[t]
\centering
\caption{\textbf{Block-causal vs.\ full-attention encoder.} TFHP test set, with the 100-frame prefix given to both.}
\label{tab:encoder}
\setlength{\tabcolsep}{6pt}
\resizebox{\linewidth}{!}{%
\begin{tabular}{lcccc}
\toprule
Encoder & LVE$\downarrow$ & Lip Vel.$\downarrow$ & Lip Read.$\downarrow$ & MOD$\downarrow$ \\
\midrule
Full attention      & 8.45 & 1.444 & 0.442 & 2.89 \\
\rowcolor{lightcyan}
Block-causal (ours) & \textbf{8.38} & \textbf{1.415} & \textbf{0.436} & \textbf{2.88} \\
\bottomrule
\end{tabular}}
\end{table}

\begin{table*}[t]
\centering
\caption{\textbf{Motion prefix, comparison with baselines.} The 100-frame (4\,s) prefix (motion and its audio) is taken from different sources, while the audio of the evaluated frames is unchanged.
We use the 79 TFHP test clips whose speaker has another test clip.
All methods use the same prefix clips.
Units as in \cref{tab:quant}.
Best per prefix source in \textbf{bold}.}
\label{tab:supp_prefix_source}
\renewcommand{\arraystretch}{1.1}
\begin{tabularx}{\textwidth}{l *{6}{>{\centering\arraybackslash}X}}
\toprule
Method & LVE$\downarrow$ & Lip Vel.$\downarrow$ & Lip Read.$\downarrow$ & MOD$\downarrow$ & Div. Exp.$\uparrow$ & Div. HP$\uparrow$ \\
\midrule
\multicolumn{7}{l}{\textit{Own prefix (same clip)}} \\
DiffPoseTalk & 10.66 & 1.88 & 0.526 & 3.65 & \textbf{4.71} & 0.089 \\
ARTalk       &  8.99 & 1.70 & 0.489 & 3.17 & 2.74 & 0.051 \\
\rowcolor{lightcyan}
EVATalk      & \textbf{8.29} & \textbf{1.44} & \textbf{0.444} & \textbf{2.88} & \textbf{4.71} & \textbf{0.133} \\
\midrule
\multicolumn{7}{l}{\textit{Same speaker, other clip}} \\
DiffPoseTalk & 10.77 & 1.89 & 0.534 & 3.69 & 4.58 & 0.084 \\
ARTalk       &  9.41 & 1.76 & 0.508 & 3.33 & 2.72 & 0.050 \\
\rowcolor{lightcyan}
EVATalk      & \textbf{8.63} & \textbf{1.53} & \textbf{0.469} & \textbf{3.08} & \textbf{4.77} & \textbf{0.135} \\
\midrule
\multicolumn{7}{l}{\textit{Other speaker}} \\
DiffPoseTalk & 11.94 & 1.95 & 0.542 & 3.95 & \textbf{5.25} & 0.099 \\
ARTalk       & 12.24 & 1.82 & 0.542 & 3.82 & 2.82 & 0.053 \\
\rowcolor{lightcyan}
EVATalk      & \textbf{11.57} & \textbf{1.68} & \textbf{0.533} & \textbf{3.66} & 4.94 & \textbf{0.138} \\
\midrule
\multicolumn{7}{l}{\textit{No prefix}} \\
DiffPoseTalk & 11.74 & 1.93 & 0.531 & 3.86 & 6.31 & 0.152 \\
ARTalk       & 11.75 & 1.73 & 0.527 & 3.76 & \textbf{8.72} & 0.124 \\
\rowcolor{lightcyan}
EVATalk      & \textbf{11.06} & \textbf{1.66} & \textbf{0.514} & \textbf{3.70} & 8.31 & \textbf{0.174} \\
\bottomrule
\end{tabularx}
\end{table*}

We also evaluate DiffPoseTalk, ARTalk, and EVATalk with the 25-token prefix replaced by prefixes from different sources (\cref{tab:supp_prefix_source}).
For all three methods, a prefix from another clip of the same speaker, which shares no temporal continuity with the evaluated frames, performs close to the clip's own prefix.
In contrast, a prefix from a different speaker degrades all lip metrics and is even worse than using no prefix in LVE and lip-reading distance.
EVATalk achieves the best lip metrics under every prefix source.
The same-speaker results also show that our encoded prefix carries person-specific motion characteristics, learned without style supervision, whereas DiffPoseTalk~\cite{sun2024diffposetalk} requires a dedicated style encoder.
Finally, an encoder trained with full attention performs on par with or slightly worse than our block-causal encoder in lip metrics (\cref{tab:encoder}).
We attribute this to a mismatch between training, where it attends to future frames, and inference, where only the prefix is available.

\begin{table}[t]
\centering
\caption{\textbf{Prefix length.} We use each clip's own prefix of $L$ tokens on all 119 TFHP test clips.
$L$ is a multiple of the 25-token encoder block.
Every row is scored from token 100 (16\,s) so that all rows cover the same frames, which is why the 25-token row differs from \cref{tab:quant}.}

\label{tab:prefix_length}
\setlength{\tabcolsep}{4pt}
\resizebox{\linewidth}{!}{%
\begin{tabular}{lcccc}
\toprule
$L$ (tokens) & LVE$\downarrow$ & Lip Vel.$\downarrow$ & Lip Read.$\downarrow$ & MOD$\downarrow$ \\
\midrule
0 (0\,s)                 & 11.05 & 1.60 & 0.501 & 3.67 \\
\rowcolor{lightcyan}
25 (4\,s, default)       &  8.62 & 1.44 & 0.447 & 2.95 \\
50 (8\,s)                &  8.43 & 1.42 & 0.442 & 2.91 \\
75 (12\,s)               &  8.26 & 1.40 & 0.431 & 2.88 \\
100 (16\,s)              &  8.15 & 1.40 & 0.432 & 2.83 \\
\bottomrule
\end{tabular}}
\end{table}

We evaluate the effect of prefix length in \cref{tab:prefix_length}.
LVE and MOD improve as the prefix grows, suggesting that a longer prefix provides more context on the person's speaking style.
Most of the gain, however, comes from the first 25 tokens (100 frames).
LVE drops by 2.43\,mm from 0 to 25 tokens, but only by 0.47\,mm from 25 to 100, and Lip Read.\ saturates at 75 tokens.
Since a longer prefix also requires a longer reference recording, we use $L = 25$ (4\,s) as the default.

\section{Overlapping-window inference ablation}
\label{supp:overlapping_inference}
\begin{table}[t]
\centering
\caption{\textbf{Window stride.} Window of 100 tokens (400 frames).
Stride $S$ in tokens, so consecutive windows overlap by $100 - S$ tokens.
$S = 100$ restarts every window without overlap.
FPS is end-to-end, including the per-position audio re-encoding.}
\label{tab:stride}
\newcolumntype{C}{>{\centering\arraybackslash}X}
\begin{tabularx}{\linewidth}{lCCC}
\toprule
Stride & Overlap & LVE$\downarrow$ & FPS$\uparrow$ \\
\midrule
$S = 100$ (no overlap) & 0\,s  & 10.57 & 254 \\
\rowcolor{lightcyan}
$S = 50$ (ours)        & 8\,s  &  8.38 & 169 \\
$S = 25$               & 12\,s &  8.35 & 102 \\
\bottomrule
\end{tabularx}
\end{table}

We ablate the proposed overlapping-window inference in \cref{tab:stride}.
Without overlap ($S = 100$), generation restarts every 100 tokens (our training length).
This degrades LVE by 2.19\,mm.
A smaller stride than our default $S = 50$ barely improves LVE but reduces FPS by 40\%, so $S = 50$ balances accuracy and speed.

\section{Seam analysis}
\label{supp:seam_analysis}
\begin{table}[t]
\centering
\caption{\textbf{Seams between generation windows.} Ratio of the motion at window/chunk boundaries to the motion at all other generated frames of the same sequence (1 = no visible seam).
Columns give the velocity and acceleration of the mesh (without head pose) and of the head rotation.
119 TFHP test clips $\times$ 3 samples.
GT: the same ratio computed on the ground truth at the boundary frames of a 4\,s or 8\,s seam spacing.
\textbf{Bold}: closest to GT.}
\label{tab:seams}
\setlength{\tabcolsep}{5pt}
\resizebox{\linewidth}{!}{%
\begin{tabular}{lcccc}
\toprule
Method (seam every) & Mesh Vel. & Mesh Acc. & Head Vel. & Head Acc. \\
\midrule
\textcolor{gray}{GT (4\,s / 8\,s)} & \textcolor{gray}{1.00 / 0.98} & \textcolor{gray}{1.00 / 0.99} & \textcolor{gray}{0.99 / 0.97} & \textcolor{gray}{1.02 / 0.98} \\
\midrule
ARTalk (4\,s)        & 1.79 & 2.29 & 3.94 & 6.98 \\
DiffPoseTalk (4\,s)  & \textbf{1.45} & 1.77 & 1.54 & 2.59 \\
EVATalk-RT (8\,s)    & 1.60 & 1.97 & 1.47 & \textbf{1.82} \\
\rowcolor{lightcyan}
EVATalk (8\,s)       & \textbf{1.45} & \textbf{1.75} & \textbf{1.46} & 2.05 \\
\bottomrule
\end{tabular}}
\end{table}

Since the baselines~\cite{Chu2025ARTalkS3, sun2024diffposetalk} generate in chunks and our methods generate in overlapping windows, we analyze the seams at the boundaries.
ARTalk and DiffPoseTalk start a new chunk every 4\,s (DiffPoseTalk still encodes the full audio first, see \cref{sec:supp_baselines}), whereas our stride of 50~tokens starts a new window every 8\,s.
For each boundary, we compute the ratio of the mesh and head velocity and acceleration at the boundary to those at all other frames (\cref{tab:seams}).
On the ground truth, this ratio is ${\approx}1$ for both spacings, so the methods are comparable despite the different spacing.
All methods show some seams, but EVATalk has the smallest or equal mesh seams and the smallest head-velocity seams, and EVATalk-RT the smallest head-acceleration seams.
ARTalk shows strong seams in head motion (up to $7\times$).
In addition, our windows produce half as many seams as the 4\,s chunks.

\section{FDD analysis}
\label{sec:supp_fdd}
\begin{table}[t]
\centering
\caption{\textbf{FDD over samples.} FDD of ARTalk and EVATalk on the 119 TFHP test clips, 10 samples each, frames after the 100-frame prefix.
Mean is the main-table number.
Best and Worst take the sample with the lowest and highest FDD per clip, and LVE is reported for that same sample.}
\label{tab:fdd_best}
\setlength{\tabcolsep}{4pt}
\resizebox{\linewidth}{!}{%
\begin{tabular}{lcccccc}
\toprule
& \multicolumn{2}{c}{Mean} & \multicolumn{2}{c}{Best FDD sample} & \multicolumn{2}{c}{Worst FDD sample} \\
\cmidrule(lr){2-3}\cmidrule(lr){4-5}\cmidrule(lr){6-7}
Method & FDD$\downarrow$ & LVE$\downarrow$ & FDD$\downarrow$ & LVE$\downarrow$ & FDD$\downarrow$ & LVE$\downarrow$ \\
\midrule
ARTalk  & \textbf{9.07} & 8.73 & 7.81 & 8.73 & \textbf{10.43} & 8.73 \\
\rowcolor{lightcyan}
EVATalk & 10.62 & \textbf{8.38} & \textbf{7.75} & \textbf{8.35} & 14.20 & \textbf{8.44} \\
\bottomrule
\end{tabular}}
\end{table}

We further investigate the upper-face dynamics deviation (FDD) of EVATalk.
FDD measures the difference between the standard deviation of the upper-face motion of the ground truth and of a generated sample.
It thus penalizes a plausible sample whose upper-face motion is simply larger or smaller than in the single ground truth.
\Cref{tab:fdd_best} shows that FDD varies more across our samples than across ARTalk's.
Our best samples are on par with ARTalk's (7.75 vs.\ 7.81), while our worst are considerably higher, which raises the mean.

\section{Baseline details}
\label{sec:supp_baselines}
\parag{ScanTalk~\cite{nocentini2024scantalk3dtalkingheads} and UniTalker~\cite{Xiangyu2024unitalker}.} We evaluate both zero-shot with their released weights, following ARTalk~\cite{Chu2025ARTalkS3}, which also reports both methods on TFHP without training them on it.
ScanTalk generalizes to arbitrary meshes, so we add its predicted displacements to the neutral FLAME template.
For UniTalker, we use its FLAME head with the generic identity.
We rigidly align every predicted frame to the ground-truth frame since both output vertices with head motion entangled.
As this alignment uses the ground truth, it can only favor these baselines.

\parag{DiffPoseTalk~\cite{sun2024diffposetalk}.} We use the official checkpoint with head pose, trained on TFHP.
We extract the style feature from the motion prefix.
Sampling uses the default settings of the official code. DiffPoseTalk denoises in 4\,s windows, but with its default settings it first encodes the audio of the whole clip, so we report its audio latency as offline.

\parag{ARTalk~\cite{Chu2025ARTalkS3}.} The officially released ARTalk model is trained on its own FLAME tracking of the TFHP videos with 100 expression coefficients, so we retrain it on TFHP~\cite{sun2024diffposetalk} (50 expression coefficients) with its official code for 50k iterations and sample with its default settings ($\tau{=}1$ and a classifier-free guidance scale of 2).
Our retrained model achieves a lower LVE than reported in the original paper (8.73 vs.\ 9.34\,mm), while our DiffPoseTalk evaluation is close to theirs (10.54 vs.\ 10.39\,mm), indicating a fair baseline.
The style reference for ARTalk is the same 100-frame motion prefix that our model receives.
For VOCASET, we halve ARTalk's chunk length to 2\,s (50 frames) for both the codec and the generator, so that every training window fits within a sentence.
We use the codec checkpoint with the lowest validation reconstruction error (6k iterations) and train the autoregressive model for 10k iterations, as for our VOCASET model.

\parag{StreamingTalker~\cite{yang2026streamingtalker} and FaceFormer~\cite{Fan2021FaceFormerS3}.} We retrain StreamingTalker on meshes generated from the TFHP FLAME fits (neutral shape, no head pose) and on the VOCASET FLAME fits, with its official code and schedules, keeping its denoising window of 60 frames.
We condition it on a one-hot training identity.
On TFHP, its 10 samples use 10 different training identities. On VOCASET, which has 8 training identities, sample $j$ uses identity $j \bmod 8$.
We additionally train FaceFormer on the VOCASET FLAME fits with its official code and schedule, and report the mean over its 8 training identities.

\section{Evaluation metrics}
\label{sec:supp_metrics}
We compute the lip vertex error (LVE) and the upper-face dynamics deviation (FDD) with the metric implementation in ARTalk's released training code~\cite{Chu2025ARTalkS3}.
As this code does not cover the remaining metrics, we implement lip velocity (Lip Vel.), lip-reading distance (Lip Read.), mouth opening distance (MOD), expression diversity (Div.\ Exp.), and head-pose diversity (Div.\ HP) ourselves. We score all methods, including the baselines, with the same implementation, and define all metrics below.
\parag{LVE.} LVE is computed as
\begin{equation*}
    \text{LVE} = \sqrt{\frac{1}{K} \sum_{k=1}^{K} \max_{v \in \mathcal{V}^\text{lip}} \bigl\| \hat V_{k,v} - V_{k,v} \bigr\|_2^2 },
\end{equation*}
where $\hat V_{k,v}$ and $V_{k,v}$ are the predicted and ground-truth positions of vertex $v$ in frame $k$, and $\mathcal{V}^\text{lip}$ are the lip vertices.

\parag{FDD.} FDD is computed as
\begin{equation*}
    \text{FDD} = \frac{100}{|\mathcal{U}|} \sum_{v \in \mathcal{U}} \Bigl| \operatorname{std}_k\bigl(\textstyle\sum_{c} \hat V_{k,v,c}\bigr) - \operatorname{std}_k\bigl(\textstyle\sum_{c} V_{k,v,c}\bigr) \Bigr|,
\end{equation*}
where $\mathcal{U}$ are the upper-face vertices and $c \in \{x, y, z\}$ indexes the coordinates.
\parag{MOD.} MOD is computed as
\begin{equation*}
    \text{MOD} = \frac{1}{K} \sum_{k=1}^{K} \bigl| \hat o_k - o_k \bigr|,
\end{equation*}
where the mouth opening $o_k$ is the mean distance between vertically opposed upper and lower inner-lip vertices in frame $k$.

\parag{Lip Vel.}
\begin{equation*}
    \text{Lip Vel.} = \frac{1}{(K-1)\,|\mathcal{V}^\text{lip}|} \sum_{k=1}^{K-1} \sum_{v \in \mathcal{V}^\text{lip}} \bigl\| \Delta \hat V_{k,v} - \Delta V_{k,v} \bigr\|_2 ,
\end{equation*}
where $\Delta V_{k,v} = V_{k+1,v} - V_{k,v}$.
\parag{Lip Read.} Lip Read.\ is computed as
\begin{equation*}
    \text{Lip Read.} = \frac{1}{K} \sum_{k=1}^{K} \Bigl( 1 - \cos\bigl(\hat f_k, f_k\bigr) \Bigr),
\end{equation*}
where $\hat f_k$ and $f_k$ are the per-frame features of frame $k$ before temporal pooling of a pretrained lip-reading network~\cite{ma2021dctcn, ma2022training}, computed on mouth crops of frontal renders of the prediction and of the ground truth.

\parag{Diversity.} As in DiffPoseTalk~\cite{sun2024diffposetalk}, we pair sample $i$ with sample $i+N/2$ of the $N=10$ samples of a sequence and average their distance over the pairs:
\begin{equation*}
    \text{Div.\ Exp.} = \frac{10}{K |\mathcal{V}| N/2} \sum_{i=1}^{N/2} \sum_{k=1}^{K} \sum_{v \in \mathcal{V}} \bigl\| \hat V^{(i)}_{k,v} - \hat V^{(i+N/2)}_{k,v} \bigr\|_2 ,
\end{equation*}
\begin{equation*}
    \text{Div.\ HP} = \frac{1}{K N/2} \sum_{i=1}^{N/2} \sum_{k=1}^{K} \bigl\| \hat r^{(i)}_k - \hat r^{(i+N/2)}_k \bigr\|_2 ,
\end{equation*}
where $\mathcal{V}$ are all mesh vertices and $\hat r_k$ is the predicted head rotation (axis-angle, rad).
\parag{Latency.} Latency is the time from the start of the audio until the first motion frame is available. It is the sum of the future audio the method needs before it can output its first frame (algorithmic latency) and the compute time to that frame, which includes encoding the audio the first frame depends on.
\parag{FPS.} FPS is the number of generated frames divided by the total run time given the full audio, including audio encoding.

Both are measured with batch size 1 on 20 test clips on an otherwise idle NVIDIA RTX 5000 Ada GPU.

\section{Additional implementation details}
\begin{table}[t]
\centering
\small
\setlength{\tabcolsep}{4pt}
\caption{\textbf{Implementation details.} Trainable parameters exclude the frozen audio encoder. EVATalk-RT has fewer trainable parameters because its audio encoder (Mimi) outputs 512-dimensional features instead of the 1024 of wav2vec~2.0, which halves the size of the audio cross-attention projections; the transformers are otherwise identical.}
\label{tab:hyperparams}
\begin{tabular}{l|>{\centering\arraybackslash}p{2.0cm}|>{\centering\arraybackslash}p{2.0cm}}
\toprule
 & \textbf{EVATalk} & \textbf{EVATalk-RT} \\
\midrule
\rowcolor[gray]{0.9}\multicolumn{3}{l}{\textbf{\textit{Transformers}}} \\
width / heads & \multicolumn{2}{c}{512 / 8} \\
depth & \multicolumn{2}{c}{8 / 8} \\
normalization & \multicolumn{2}{c}{pre-norm LayerNorm} \\
latent dim & \multicolumn{2}{c}{64} \\
trainable parameters & 76.1M & 67.6M \\
\midrule
\rowcolor[gray]{0.9}\multicolumn{3}{l}{\textbf{\textit{Optimizer}}} \\
optimizer & \multicolumn{2}{c}{AdamW ($\beta_1 = 0.9$, $\beta_2 = 0.999$)} \\
weight decay & \multicolumn{2}{c}{0.01} \\
learning rate & \multicolumn{2}{c}{1e-4} \\
warmup steps & \multicolumn{2}{c}{1k (linear)} \\
learning-rate decay & \multicolumn{2}{c}{linear, to $0.1\times$ at 200k} \\
batch size & \multicolumn{2}{c}{64} \\
training steps & \multicolumn{2}{c}{50k} \\
EMA decay & \multicolumn{2}{c}{0.9999} \\
\bottomrule
\end{tabular}
\end{table}
We provide additional model and hyperparameter details in Table~\ref{tab:hyperparams}.

\section{More in-depth ethical discussion}
Our framework enables applications such as virtual assistants, telepresence and the animation of digital avatars, but it also carries ethical risks, including the creation of deceptive videos (``deepfakes''), violations of privacy, and the spread of misinformation.
EVATalk generates FLAME motion parameters rather than images, and is trained only on datasets released by prior work for research on speech-driven 3D facial animation~\cite{sun2024diffposetalk, VOCA2019}.
For the photorealistic avatars in our supplementary video, we animate faces generated with Stable Diffusion, which depict no real person, and render them with GAGAvatar~\cite{chu2024gagavatar}. All components are used under their research licenses.
Every avatar video is clearly labeled ``AI-generated $\cdot$ EVATalk''. Avatars speak either synthetic voices generated with ElevenLabs or speech from the TFHP test set~\cite{sun2024diffposetalk}.
We will release our code and models for research purposes only, and we encourage the development of detection and watermarking techniques for synthetic talking-head content.

\end{document}